\pdfoutput=1
\documentclass[11pt]{article}
\PassOptionsToPackage{hyphens}{url}
\usepackage[preprint]{acl}
\usepackage[english]{babel}
\usepackage{float,adjustbox,placeins,xurl}
\usepackage{times}
\usepackage{latexsym}
\usepackage[utf8]{inputenc}
\usepackage[T1]{fontenc}
\usepackage{microtype}
\usepackage{amsmath,amssymb,amsfonts,amsthm,mathtools}
\usepackage{booktabs,tabularx}
\usepackage{multirow}
\usepackage{graphicx}
\usepackage{xcolor}

\newtheorem{theorem}{Theorem}
\newtheorem{lemma}{Lemma}
\newtheorem{proposition}{Proposition}
\newtheorem{corollary}{Corollary}
\newtheorem{definition}{Definition}

\newcommand{\Abar}{\bar A}
\newcommand{\Bbar}{\bar B}

\newcommand{\lmax}{\lambda_{\max}}
\newcommand{\lmean}{\lambda_{\mathrm{mean}}}
\newcommand{\eetwoe}{\mathrm{e2e}}
\newcommand{\norm}[1]{\left\lVert #1 \right\rVert}

\title{Predicting Answer Changes after Context Edits\\in Mamba and Transformers}

\author{
 \textbf{Md Najmus Swaqeeb\textsuperscript{1,*}},
 \textbf{Ibne Farabi Shihab\textsuperscript{1,*}},\\
 \textbf{Abu Sa-Adat Mohamed Moon-Im Al Ahsan\textsuperscript{1}},
 \textbf{Raiyan Ahmed\textsuperscript{2}},
 \textbf{Sanjeda Akter\textsuperscript{1}}
 \\[1ex]
 \textsuperscript{1}BRAC University, Bangladesh\\
 \textsuperscript{2}North South University, Bangladesh
 \\[1ex]
 \textsuperscript{*}Equal contribution.
 \\[1ex]
 {\small
   \textbf{Correspondence:}
   \href{mailto:ibnfarabishihab@gmail.com}{ibnfarabishihab@gmail.com}
 }
}
\hypersetup{pdftitle={Predicting Answer Changes after Context Edits in Mamba and Transformers}}
\makeatletter
\ifacl@anonymize
  \hypersetup{pdfauthor={}}
\else
  \hypersetup{pdfauthor={Md Najmus Swaqeeb, Ibne Farabi Shihab, Abu Sa-Adat Mohamed Moon-Im Al Ahsan, Raiyan Ahmed, Sanjeda Akter}}
\fi
\makeatother
\begin{document}
\maketitle

\begin{abstract}
When will a context edit change a language model's answer, and which edits should an auditor with limited time test first? We study both questions on Mamba models and Transformers, using two signals from the original prompt: the margin, or score gap between competing answers, and its derivative, which estimates how an edit moves that gap. On new fact swaps, the derivative calls 195 and 190 of 216 outcomes correctly at two Mamba-1 checkpoints, against 147 and 167 when it leaves out the competing answer. On LAMBADA the margin alone, which needs no gradient, finds more changed answers than uniform selection on all four models. Ordering questions and ordering edits behave differently. On ARC-Challenge, at least one edit makes Qwen2.5-7B's correct answer wrong on 47 questions. Ordering questions by predicted risk places 31 of them in the first 100, against 12.12 on average in random order. Ordering the edits often finds more failures at the first edit tried. But under our one deadline rule it is not shown to confirm more than a fixed, unranked order: every paired interval includes zero. An edit ranker should be judged against that order, on the same clock.
\end{abstract}

\section{Introduction}
\label{sec:intro}

In a list of questions and answers, changing \emph{day} to \emph{date} in a question about Albert Namatjira changes a language model's answer about Abraham Lincoln. The model places Lincoln's inauguration on April 15, 1865 instead of March 4, 1861. Neither the question about Lincoln nor any of the four candidate answers has changed. How could an auditor have chosen this particular edit to test?

The original prompt tells us how narrowly the answer won. To forecast how an edit affects that lead, we can differentiate the scores of the competing choices. But an accurate forecast need not make a better audit. Each flagged edit must be run, a derivative costs time, and a second try can repair a poor first. We ask what a forecast is worth.

A forecast can rank in two senses. It can set the \emph{query order}, which question to visit next, or the \emph{edit order within a query}, which edit to try next. The original margin is the same for every edit of a prompt, so alone it ranks only queries.

\begin{figure*}[t]
\centering
\includegraphics[width=\textwidth]{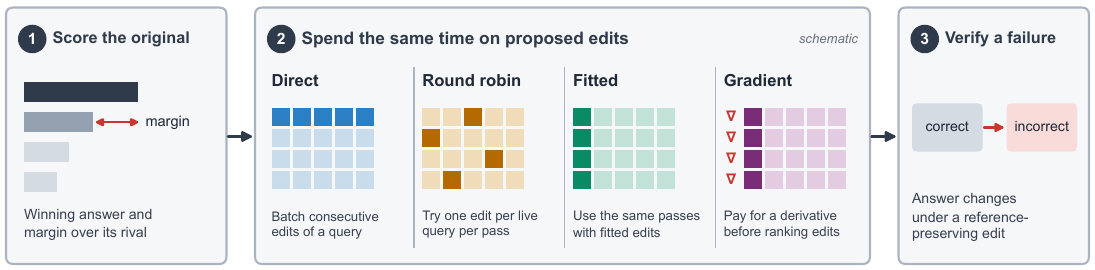}
\caption{Four ways to spend the same audit time. All visit queries in one forecast order. In each schematic grid, rows are queries, squares are edits and dark squares are tried first. \emph{Direct} batches all edits of a query. \emph{Round robin} tries one edit per unresolved query per pass, in a fixed, unranked order. \emph{Fitted} and \emph{Gradient} keep that schedule but order each query's edits by a forecast, and Gradient first pays for a derivative ($\nabla$). Appendix~\ref{app:audit-map} defines edit sets and clocks. Comparing Fitted with round robin isolates the edit order.}
\label{fig:audit-clock}
\end{figure*}

We first predict \emph{flips}, where a rival overtakes the original winner, in controlled fact lists and natural text. We then audit answer-preserving edits in ComQA and ARC-Challenge, on Mamba models and Transformers, for \emph{failures}, where a correct answer becomes incorrect. Four policies share a deadline and a forecast-ordered queue (Figure~\ref{fig:audit-clock}). Mamba's recurrent scan also shows why hidden-state persistence alone says little about answer changes.

We make four contributions. (i)~On controlled Mamba-1 swaps, the derivative of the score gap between two answers predicts flips better than the derivative of the target answer's score alone (Figure~\ref{fig:heldout-flips}, Table~\ref{tab:swap-prob-control}). (ii)~On LAMBADA, the margin finds more flips than uniform selection on all four models, in post-hoc exact tests (Table~\ref{tab:natural-survival}). (iii)~A fitted query order brings queries with a failing edit forward on a 7B Transformer. A fitted edit order, which adds descriptors of the edit, finds more failures at the first edit on Mistral-7B (50 against 35, paired interval $[2,29]$) and, in count, in five of six other comparisons (Table~\ref{tab:ranking-pays}). (iv)~Under a shared deadline, a fitted edit order is not shown to confirm more failures than an unranked one on any panel (Tables~\ref{tab:rr-control}, \ref{tab:arc-main} and~\ref{tab:arc-all-contrasts}, Figure~\ref{fig:paired-audit}).

\section{Related Work}
\label{sec:related_work}

\paragraph{Recurrence and recall.}
Structured and diagonal state-space models process long sequences by linear recurrence \citep{gu2020hippo,gu2021efficiently,gupta2022diagonal,gu2022parameterization,smith2023s5,fu2023hungry,mehta2023gss,poli2023hyena}. Mamba makes it input dependent \citep{gu2023mamba,cirone2024theoretical}, Mamba-2 relates it to semiseparable attention \citep{dao2024mamba2}, and Mamba-3 revises the state update \citep{lahoti2026mamba3}. Recall and state-tracking work studies which dependencies these models can represent \citep{arora2024zoology,arora2024based,jelassi2024repeat,merrill2024illusion,sarrof2024expressive} and learn \citep{bengio1994learning,pascanu2013difficulty,huang2025selectivity,trockman2024mimetic,zucchet2024recurrent,okpekpe2025revisiting}. We instead ask when edits change trained models' answers.

\paragraph{Token contributions in Mamba.}
We build on token-contribution decompositions \citep{ali2025hidden,zimerman2025explaining,ye2025longmamba,pitorro2025latim,jafari2024mambalrp}, studies of state collapse \citep{chen2024stuffed,vo2025demystifying} and mode decompositions \citep{bhattacharya2026instrument}. Timestep and decay estimates also guide token selection \citep{ye2025longmamba,benkish2025decimamba,wang2025recency}. We compare these signals with quantities that depend on the competing answers.

\paragraph{Attribution and intervention.}
Work on Transformers has examined attention weights \citep{jain2019attention,wiegreffe2019attention,jacovi2020towards}, value norms \citep{kobayashi2020attention} and logit contrasts \citep{yin2022interpreting,ferrando2023explaining}, and work on Mamba has used direct interventions \citep{sensharma2024locating,endy2025knockout}. Appendix~\ref{app:related} maps these across architectures. We use the identity behind integrated gradients \citep{sundararajan2017axiomatic}, Markov parameters \citep{kalman1960,kailath1980linear,antoulas2005approximation} and random trace-estimation probes \citep{hutchinson1989stochastic,avron2011randomized}. We test forecasts by running edits.

\paragraph{Choosing edits to test.}
First-order estimates of an edit's effect are well established: HotFlip uses them to choose token substitutions \citep{ebrahimi-etal-2018-hotflip}, and attribution patching and AtP* to approximate interventions on activations \citep{syed-etal-2024-attribution,kramar2024atp}. Low confidence is a known sign of error \citep{hendrycks2017baseline}, and sensitivity to choice order is conjectured to arise when a model is unsure between its top choices \citep{pezeshkpour-hruschka-2024-large}. Behavioral test suites supply edits to run \citep{ribeiro-etal-2020-beyond}. We claim no new estimate. We test whether ordering queries and edits by a forecast confirms more failures in the same time.

\section{From Persistence to a Change of Answer}
\label{sec:theory}

Our forecasts use two quantities: the \emph{original margin}, the winner's lead over its closest rival, and the \emph{contrast derivative}, the first-order effect of an edit on a lead.

With fixed matrices, a Mamba layer maps the input at position $s$ to the scan output at $t$ by
\begin{equation}
K_{t,s} = C_t\Abar_t\cdots\Abar_{s+1}\Bbar_s.
\label{eq:status-kernel}
\end{equation}
Here $\Bbar_s$ writes the input to the state, the $\Abar$ factors propagate it and $C_t$ reads it. A state can persist in a direction the source never writes or the query never reads. Even a large $K_{t,s}$ does not say which answer it favors (Appendix~\ref{app:proofs}). Edits can change the matrices, so we use full-model scores.

\paragraph{Will a finite edit change the winner?}
\label{sec:e2e_transfer_theory}
Let $z_t$ hold the candidates' scores at query position $t$ for embeddings $E$ (mean token log probabilities for multi-token answers). A \emph{contrast} is a difference of two such scores. The original winner $v$ leads rival $j$ by the contrast $g_{v,j}=z_{t,v}-z_{t,j}$. The winner changes when a lead falls below zero. The theorem sums local changes in a lead along the edit path.

\begin{theorem}[Finite edits and stability]
\label{thm:pathwise_transfer}
Let $E'$ have the same shape as $E$ and differ only on a span $S$. Put $\delta_S=E'_S-E_S$ and $E(\alpha)=E+\alpha(E'-E)$. Suppose $g_{v,j}$ is continuously differentiable in a neighborhood of this segment. Write $d(\alpha)=\nabla_{E_S}g_{v,j}(E(\alpha))$ and $\Delta g=g_{v,j}(E')-g_{v,j}(E)$. Then
\begin{align}
 \Delta g &= \int_0^1\langle d(\alpha),\delta_S\rangle\,d\alpha,
 \label{eq:path_integral}\\
 |\Delta g| &\le \norm{\delta_S}_2\int_0^1\norm{d(\alpha)}_2\,d\alpha.
 \label{eq:path_bound}
\end{align}
The winner is unchanged if the bound in \eqref{eq:path_bound} is smaller than $g_{v,j}(E)$ for each $j\ne v$. In particular, it suffices that every bound be smaller than the original margin $\min_{j\ne v}g_{v,j}(E)$.
\end{theorem}

Equation~\eqref{eq:path_integral} is the fundamental theorem of calculus along the edit path, the identity behind integrated gradients \citep{sundararajan2017axiomatic}, and Cauchy--Schwarz gives \eqref{eq:path_bound}.

\paragraph{Margin and contrast derivative.}
The original margin needs one forward pass and is the same for every edit of a prompt, so it can suggest which query to test. The contrast derivative $\langle d(0),\delta_S\rangle$ needs a backward pass and is specific to the edit. To first order, the lead after the edit is $g_{v,j}(E)+\langle d(0),\delta_S\rangle$, and a negative value for some rival forecasts a new winner. Certifying stability needs an error bound on the integral estimate. We report none and evaluate margin and derivative as forecasts.

\section{Predicting Answer Changes}
\label{sec:experiments}

We test whether forecasts can call flips on controlled color-register swaps and can pick which prompts to check on a limited alert budget, there and on natural text. For an edit that preserves the correct answer, we count a \emph{failure} only when a correct prediction becomes incorrect. We call a reversal of the original order a \emph{flip} even when the intervention itself changes the intended answer. Section~\ref{sec:ranking} then ranks edits with forecasts built from these signals, refitted for each task.

\subsection{Source Attribution as a Diagnostic}
\label{sec:exp_rung12}

Persistence alone does not separate solved from failed runs. In a small gated recurrence trained for delayed recall, the largest forget gate $\lmax$ sits at its clipping ceiling of $.999999$ in all eight length-384 runs, five of which fail. We therefore forecast with contrasts between competing scores, which include the readout (Appendix~\ref{app:controlled}).

\subsection{Predicting Changes in a Color Register}
\label{sec:keyswap}

\paragraph{Changing the queried fact.}
We vary the queried name and position in a four-record register, giving 72 prompts from 24 held-out names for each of Mamba-1 130M and 370M. Replacing the queried color with a distractor's color changes the intended answer. It shifts the two-answer margin by 2.09 and 2.35 logits and reverses the order on 24 and 38 prompts. A neutral-token control gives shifts of $-1.79$ and $-.46$ logits. For the flip test, let $g$ be the signed margin, target minus competitor, and the scalar $d$ its derivative in the removed direction, so that to first order the swap changes $g$ by $-d$. The \emph{sign rule} predicts a flip when $g$ and $g-sd$ differ in sign; the target-only rule takes $d$ from the target score alone. That rule omits the competitor's derivative by construction, although the swap writes the competitor's color into the context. The comparison tests what that term adds, not whether the contrast beats a strong baseline. We fit one scale $s\ge0$ per derivative on 270 disjoint pilot swaps, then score 216 new ones.

\begin{figure}[t]
\centering
  \includegraphics[width=\columnwidth]{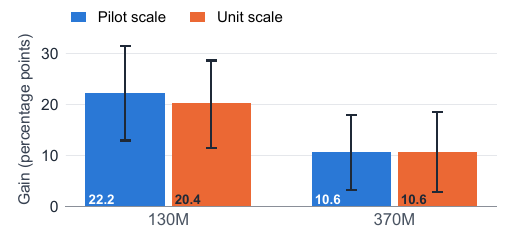}
  \caption{Gain in correct flip predictions on 216 held-out two-answer swaps when the original-input derivative of the target score is replaced by that of the target--competitor contrast. Blue and orange bars use pilot-fitted and unit scales. Error bars are intervals, joint over both scales and both checkpoints. All lie above zero.}
\label{fig:heldout-flips}
\end{figure}

\paragraph{The contrast calls flips better.}
With the scale frozen, the contrast sign rule predicts 195 and 190 of the 216 new outcomes correctly at 130M and 370M. The target-only rule predicts 147 and 167, and always predicting no flip gives 128 and 126. The paired gains have intervals $[13.0,31.5]$ and $[3.2,18.1]$ percentage points (Figure~\ref{fig:heldout-flips}).

\paragraph{Orienting the derivative.}
Oriented to the original winner and added to the size of the margin, the contrast derivative raises AUC from .706/.635 to .983/.957 at 130M/370M in retrospective logistic fits. The signed margin alone gives .835/.773 (Tables~\ref{tab:swap-prob-control} and~\ref{tab:swap-signed-logistic}). In the notation of Section~\ref{sec:theory}, $|g|$ is the winner's lead and $\operatorname{sgn}(g)\,d=-\langle d(0),\delta_S\rangle$. The flip score $\operatorname{sgn}(g)(s d-g)$, thresholded at zero, reproduces the sign rule away from ties and has retrospective AUC .977/.961.

The gain depends on this orientation. Added to the signed margin, the contrast derivative gives .835/.771 and the target derivative .836/.771 (Appendix~\ref{app:swaps}). The sign rule calls a flip for $sd>g$ when $g>0$ but for $sd<g$ when $g<0$. No linear score in $(g,d)$ can represent this, while one in $|g|$ and $\operatorname{sgn}(g)d$ can.

\begin{table}[t]\centering\small
\begin{tabular}{@{}lrrr@{}}\toprule
Model & $|g|$ only & $|g|$ + Target & $|g|$ + Contrast\\\midrule
130M & .706 / 129 & .853 / 154 & .983 / 200\\
370M & .635 / 124 & .852 / 167 & .957 / 186\\
\bottomrule\end{tabular}
\caption{Retrospective logistic forecasts of flips on 216 held-out swaps per checkpoint (rows). Columns use the margin size $|g|$ alone or add a derivative oriented to the original winner. Fits use the 270-swap pilot. Cells give AUC / number correct at threshold $.5$ (no intervals). Contrast is highest. The signed margin alone reaches AUC .835/.773 (Appendix Table~\ref{tab:swap-signed-logistic}).}\label{tab:swap-prob-control}
\end{table}

\paragraph{Ranking swap effects.}
The contrast derivative ranks swap effects better at the midpoint of the path in \eqref{eq:path_integral} than at the original input. Its rank correlations on the 72 prompts rise from $.22$ and $.37$ to $.91$ and $.77$, while the target derivative's are negative at the original input (Appendix Table~\ref{tab:keyswap}). Added to a forecast of original recall, the initial contrast derivative does not help. The Brier score changes by $+.0001$ at 130M (95\% interval $[-.022,.024]$) and worsens by $+.024$ at 370M ($[.012,.037]$).

\paragraph{Changing two distractors.}
Adding a directional derivative to the margin is not shown to find more failures. With the queried record intact, we swap two other colors in 4,608 six-choice contexts per checkpoint and let each rule flag one fifth of the initially correct predictions. The original margin finds 73 of 104 failures (70.2\%) at 130M and 82 of 126 (65.1\%) at 370M. With the derivative added it finds 72 and 77, and both paired recall intervals include zero (Table~\ref{tab:nested-alerts}). Alone, both gradient probes (token influence and a contrast probe) find fewer than the margin at both sizes (Appendix~\ref{app:swaps}).

\begin{table}[t]
\centering\small
\setlength{\tabcolsep}{3pt}
\begin{adjustbox}{max width=\linewidth}
\begin{tabular}{@{}lrr@{}}\toprule
 & 130M & 370M\\\midrule
Eligible queries & 995 & 1,361\\
Failures / alerts & 104 / 199 & 126 / 272\\
\midrule
Margin & 73 & 82\\
Token influence & 34 & 61\\
Margin + probe & 72 & 77\\
Recall diff. (pp) & $[-3.4,4.2]$ & $[-13.0,3.7]$\\
\bottomrule\end{tabular}
\end{adjustbox}
\caption{Failures detected on six-choice distractor swaps when each rule flags one fifth of the initially correct queries. Columns are Mamba-1 checkpoints. The last row is the paired interval for recall, Margin + probe minus Margin, adjusted over both checkpoints (Appendix Table~\ref{tab:nested-controls} has other controls). Token influence is a gradient probe. Neither interval shows a gain.}
\label{tab:nested-alerts}
\end{table}

\subsection{Editing Natural Text}
\label{sec:exp_natural}

\paragraph{LAMBADA.}
We use 256 held-out English passages whose final word occupies one token and occurs at least four positions earlier \citep{paperno-etal-2016-lambada}. We score this word against three alternatives from the passage, then replace its earlier occurrence with the first alternative. Each rule may flag one fifth of the passages on which the original answer was correct.

\begin{table*}[t]
\centering\small
\setlength{\tabcolsep}{4pt}
\begin{adjustbox}{max width=\linewidth}
\begin{tabular}{@{}lrrrrrrrrrr@{}}
\toprule
 & & & & \multicolumn{7}{c}{Flips found at the same alert budget}\\
\cmidrule(l){5-11}
Model & Correct & Flips & Alerts & Uniform & Raw margin & Distance & +Decay & +Margin & +Target grad. & +Contrast grad.\\
\midrule
Mamba-1 130M & 245 & 131 & 49 & 26.2 & 38 & 28 & 26 & 38 & 38 & 42 \\
Mamba-1 370M & 249 & 123 & 49 & 24.2 & 37 & 23 & 22 & 34 & 36 & 36 \\
Mamba-2 1.3B & 249 & 114 & 49 & 22.4 & 32 & 19 & 20 & 28 & 32 & 36 \\
Pythia 1.4B & 251 & 120 & 50 & 23.9 & 34 & 24 & \textemdash & 28 & 33 & 38 \\
\bottomrule
\end{tabular}
\end{adjustbox}
\caption{LAMBADA source substitutions on the same 256 passages. Rows are models. Correct, Flips and Alerts count originally correct passages, those among them that flip, and the one-fifth budget. The remaining columns count flips found. Uniform is the expected count under random selection, Raw margin uses only the initial top-two gap, and the $+$ columns start with source distance; the two derivative columns also include the margin. Pythia has no selective-scan decay. Uniform and Raw margin are post hoc; the text gives exact tests of one against the other, and intervals for some $+$ columns. Raw margin exceeds Uniform on every model and is never below +Margin.}
\label{tab:natural-survival}
\end{table*}

\paragraph{The margin flags flips.}
The original margin alone finds more flips than uniform selection expects on all four models, 32 to 38 against 22.4 to 26.2 (Table~\ref{tab:natural-survival}). %
Both columns are post hoc. Exact one-sided hypergeometric tests give $p=.0001$, $.00003$, $.0018$ and $.0011$ in table order, all below $.01$ after Bonferroni correction for four models. On both Mamba-1 checkpoints, adding the margin to source distance also finds 12 more flips in 49 alerts than adding middle-layer transition decay. The precision gain is 24.5 points, with simultaneous intervals $[2.0,46.9]$ and $[6.1,49.0]$. With the contrast derivative added, distance and margin find 42 and 36 flips, against 38 and 34 without it. The original margin alone finds 38 and 37.

\paragraph{Uncertain gains elsewhere.}
On Mamba-2 1.3B \citep{dao2024mamba2} and Pythia-1.4B \citep{biderman2023pythia}, the adjusted intervals do not establish gains. Added to distance, the margin finds 28 flips against 20 for decay in 49 Mamba-2 alerts ($[-6.1,38.8]$ precision points). Adding the contrast derivative finds 36 there and 38 in 50 Pythia alerts, against 28 without it on each ($[-2.0,34.7]$ and $[-2.0,36.0]$).

\paragraph{Grammatical agreement.}
LAMBADA substitutions can change the intended ending, so these counts measure sensitivity. Agreement-preserving edits built from BLiMP \citep{warstadt-etal-2020-blimp-benchmark} and Marvin--Linzen prefixes \citep{marvin-linzen-2018-targeted} yield at most 18 failures per edit type and Mamba-1 checkpoint, short of the prespecified 20-flip threshold (Appendix Table~\ref{tab:grammaredits}).

\section{Ranking Context Edits}
\label{sec:ranking}

We now rank queries, and the edits within each query. We first measure what each order brings forward, then audit under a deadline with one shared query queue. There, comparing fitted and unranked orders on one schedule isolates the edit order.

\paragraph{Edits and failures.}
ComQA is a collection of community questions grouped by paraphrase \citep{abujabal-etal-2019-comqa}. We present four question--answer records and ask the model to choose the answer to one query. Rewording any nonempty subset of the four questions gives 15 edits, with the query and the four answers fixed. On ARC-Challenge the edits reorder the answer choices (Section~\ref{sec:arc-order}). A query is \emph{affected} when its original answer is correct and at least one of its 15 edits makes it incorrect. A failure is \emph{confirmed} only by running the edit, so a large derivative or small margin alone never counts. Each query counts at most once.

\paragraph{Search rules.}
All four policies pay to score the original prompts and visit queries in the same forecast order. \emph{Direct} batches all 15 edits of a query. \emph{Round robin} (RR) tries one edit per unresolved query before returning to any, in a fixed, unranked edit order. \emph{Fitted} and \emph{Gradient} use the RR schedule but order each query's edits with a logistic ranker. For the original panel we fit both rankers on 100 development queries. The fresh-panel fits use their own development targets before the held-out originals are evaluated.
Fitted uses the original margin, token edit distance, edit position and number of changed records. Gradient also uses the contrast derivative (leading minus runner-up score), and pays for a backward pass only on its first visit to a query.

\subsection{First Choice and Query Order}

\begin{table}[t]
\centering\small
\setlength{\tabcolsep}{3.5pt}
\begin{adjustbox}{max width=\linewidth}
\begin{tabular}{@{}lrrrr@{}}\toprule
\multicolumn{5}{@{}l}{\emph{Edit order: failures found by the first edit, no deadline}}\\
Panel & Affected & Unranked & Fitted & Grad.\\\midrule
ComQA, Mamba-1 130M$^{\dagger}$ & 41 & 16 & 32 & 30\\
ComQA, Mamba-1 370M$^{\dagger}$ & 41 & 19 & 31 & 31\\
ARC, Pythia 1.4B BF16 & 89 & 67 & 82 & 82\\
ARC, Pythia 1.4B FP32$^{\dagger}$ & 92 & 63 & 92 & 92\\
ARC, Qwen2.5-7B BF16 & 49 & 15 & 13 & 13\\
ARC, Qwen2.5-7B FP32$^{\dagger}$ & 45 & 13 & 19 & 20\\
ARC, Mistral-7B BF16 & 110 & 35 & 50$^{*}$ & 51$^{*}$\\
\midrule
\multicolumn{5}{@{}l}{\emph{Query order: ARC, Qwen2.5-7B, 47 affected, with deadline}}\\
 & & & Risk & Random\\\midrule
\multicolumn{3}{@{}l}{Affected among the first 100} & 31 & 12.12\\
\multicolumn{3}{@{}l}{Confirmed by Direct} & 33.75 & 19.62\\
\multicolumn{3}{@{}l}{Confirmed by RR} & 31 & 29.62\\
\multicolumn{3}{@{}l}{RR $-$ Direct} & $-2.75$ & $+10^{*}$\\
\bottomrule\end{tabular}
\end{adjustbox}
\caption{What each sense of ranking brings forward. Top: queries whose first edit is a failure, out of those affected. Bottom: a separate queue study; Random averages 8 fixed orders. $^{*}$Adjusted 95\% paired interval excludes zero (top: against Unranked). $^{\dagger}$Post hoc. Other counts are descriptive. Fitted beats the unranked edit in count on every row but Qwen2.5-7B BF16.}\label{tab:ranking-pays}
\end{table}

\begin{table*}[t]
\centering
\setlength{\tabcolsep}{4.5pt}
\begin{adjustbox}{max width=\linewidth}\begin{tabular}{@{}lrrrrrrlll@{}}\toprule
 & & \multicolumn{4}{c}{Confirmed by deadline} & & \multicolumn{3}{c}{Paired adjusted 95\% CI}\\
 \cmidrule(lr){3-6}\cmidrule(lr){8-10}
Model & Affected & Direct & RR & Fitted & Grad. & Clock (s)& RR $-$ Direct & Fitted $-$ RR & RR $-$ Grad.\\\midrule
\multicolumn{10}{@{}l}{\emph{Original ComQA, 200 queries}}\\
Mamba-1 130M & 41 & 27.75 & 32 & 34 & 26 & 10.33 & $[-6,15]$ & $[-5,10]$ & $[-3,16]$\\
Mamba-1 370M & 41 & 29.5 & 36 & 33 & 31 & 26.55 & $[-2.25,16]$ & $[-8,0]$ & $[0,12]$\\
Mamba-2 1.3B & 24 & 20 & 21 & 22 & 14 & 80.03 & $[-6,8]$ & $[-4,6]$ & $[0,16]$\\
Pythia 1.4B$^{\S}$ & 26 & 20.25 & 26 & 26 & 20 & 61.61 & $[0.75,12.75]$ & $[0,0]$ & $[1,13]$\\
\midrule\multicolumn{10}{@{}l}{\emph{Fresh ComQA, 240 queries}}\\
Mamba-1 130M$^{\S}$ & 54 & 36 & 50 & 50 & 41 & 20.71 & $[3,26]$ & $[-5,5]$ & $[0,19]$\\
Qwen2.5-7B & 7 & 4 & 4 & 3 & 2 & 95.28 & $[-5,5]$ & $[-4,0]$ & $[0,7]$\\
\bottomrule\end{tabular}\end{adjustbox}
\caption{ComQA audit with the query queue, deadline and scoring matched within each row. Counts average four rotations. RR uses a fixed unranked edit order, and Fitted and Gradient use the same schedule. On both panels RR was added after earlier audits of the same queries; Appendix~\ref{app:audit-map} labels the fresh-panel comparison post hoc. $^{\S}$Near ceiling: RR confirms 26 of 26 and 50 of 54 affected queries, so the row cannot separate the edit orders. Intervals are in confirmed failures; Table~\ref{tab:comqa-grad-contrasts} gives all six adjusted contrasts. Every Fitted $-$ RR interval includes zero.}\label{tab:rr-control}
\end{table*}

\paragraph{First edit within a query.}
With one edit per query and no deadline, a ranked edit finds more failures than an unranked one on Mistral-7B: Fitted finds 50 and Gradient 51, against 35 ($[2,29]$ and $[2,30]$). Only this model has paired intervals against the unranked edit. In count, Fitted also finds more in five of the other six rows of Table~\ref{tab:ranking-pays}. Of those, four are post hoc and one is BF16 Pythia; Pythia on ARC answers below chance (Section~\ref{sec:arc-order}). In the sixth, Qwen2.5-7B \citep{qwen2024technical} in BF16, both rankers find fewer, 13 against 15 (Appendix Tables~\ref{tab:break-even-clocks}, \ref{tab:first-edit}, \ref{tab:arc-backup} and~\ref{tab:arc-precision}). The derivative is not shown to improve this first choice. On Pythia ComQA, Fitted finds 22 of 26 affected queries and Gradient 17 (difference 5, adjusted $[-2,13]$). Gradient aligns tokens and resamples changed spans of unequal length; on equal-length paraphrases the two rankers stay close, in sets too small to isolate alignment error.

\paragraph{Query order.}
Ranking questions by forecast risk brings affected ones forward. In a separate queue study on ARC with Qwen2.5-7B, the risk order (highest fitted risk over a question's edits first) places 31 of 47 affected questions among the first 100, against 12.12 on average in random order. The affected count is 47 here, 49 in the BF16 audit and 45 in the FP32 repeat of Table~\ref{tab:arc-main}. By the deadline, Direct gains more from the risk order than RR (Table~\ref{tab:ranking-pays}): random orders raise RR minus Direct by $+12.75$ failures $[+4.88,+21.04]$ (Appendix~\ref{app:arc-queue}). This is one checkpoint, and the change within Direct or RR alone has no paired interval.

\subsection{Finding Failures under a Deadline}
\label{sec:exp_comqa}

\paragraph{Clock.}
After scoring the originals, every policy may search for half the time that testing every edit would take, estimated in development. A query retires once an edit changes its answer, but only a correct original counts toward confirmed failures. The Lincoln example of Section~\ref{sec:intro} is from Mamba-1 130M on ComQA. On fused 130M/370M kernels, a backward pass takes 34/68 ms, a single edit 13/26 ms and a batched 15-edit scan 66/201 ms. Gradient must repay the single edits it displaces. Appendix Tables~\ref{tab:time-only} and~\ref{tab:comqa_live} give earlier audits.

\paragraph{Fitted against round robin.}
Fitted is not shown to confirm more failures than RR on ComQA. On 240 fresh queries, which exclude all earlier targets and distractors, each confirms 50 failures on Mamba-1 130M, close to the ceiling of 54, in a post-hoc four-arm comparison (Fitted $-$ RR $[-5,5]$; Table~\ref{tab:rr-control}). That interval includes zero on every other ComQA panel too. An earlier run agrees; ordering its queue by the original margin alone confirms within one failure of RR on every panel (Appendix Table~\ref{tab:rr-forward}).

\begin{figure*}[t]
\centering
\includegraphics[width=\textwidth]{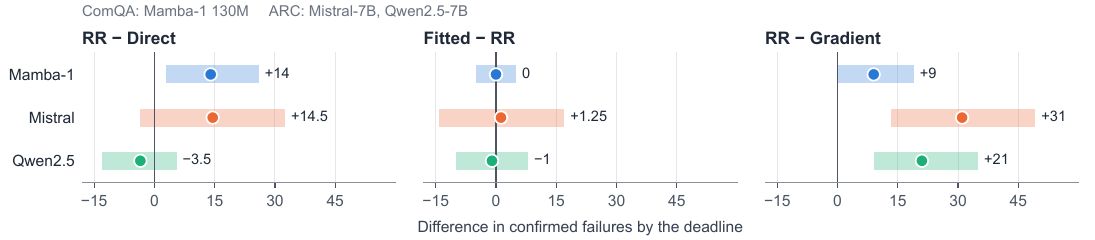}
\caption{Question-paired differences in confirmed failures under matched clocks, one comparison per panel, in three audits: Mamba-1 130M on the 240 fresh ComQA queries (four-arm rerun), and Mistral-7B and Qwen2.5-7B on ARC in BF16. Dots and labels give the differences; bands are 95\% intervals adjusted across the six contrasts per checkpoint. Fitted uses the same schedule as round robin (RR). Pythia BF16 and OLMo-2 on ARC are not shown, although they too have at least 20 affected development questions. The other audits are in Tables~\ref{tab:rr-control}, \ref{tab:arc-main} and~\ref{tab:arc-all-contrasts}. Fitted $-$ RR includes zero in all three audits.}
\label{fig:paired-audit}
\end{figure*}

\paragraph{Round robin against Direct and Gradient.}
On the same Mamba-1 130M panel, RR confirms 50 failures against 36 for Direct ($[3,26]$; Figure~\ref{fig:paired-audit}). Gradient confirms 41. Fitted minus Gradient is $[2,17]$, but RR minus Gradient, $[0,19]$, includes zero. On the original panels RR minus Direct excludes zero only on Pythia.

\paragraph{Few failures at 7B on ComQA.}
At 7B, rewording changes too few answers to rank the methods: Qwen2.5-7B has seven affected queries out of 239 correct originals on the fresh panel. With greedy decoding, each ranker's first edit breaks eight of 220 correct text matches (Appendix~\ref{app:fresh-comqa}). On a post-hoc panel whose target question is a third human wording, absent from its record, Qwen2.5-7B changes 3 of 186 originally correct answers and Mistral-7B 9 of 168 (Appendix Table~\ref{tab:hard-comqa}).

\begin{table*}[t]
\centering
\setlength{\tabcolsep}{4.5pt}
\begin{adjustbox}{max width=\linewidth}\begin{tabular}{@{}lrrrrrrrlll@{}}\toprule
 & \multicolumn{2}{c}{Exhaustive} & \multicolumn{4}{c}{Confirmed by deadline} & & \multicolumn{3}{c}{Paired adjusted 95\% CI}\\
\cmidrule(lr){2-3}\cmidrule(lr){4-7}\cmidrule(lr){9-11}
Model & Correct & Affected & Direct & RR & Fitted & Grad. & Clock (s) & RR $-$ Direct & Fitted $-$ RR & RR $-$ Grad.\\\midrule
Qwen2.5-7B (BF16) & 341 & 49 & 35.50 & 32 & 31 & 11 & 29.77 & $[-13,5.5]$ & $[-10,8]$ & $[9,35]$\\
Qwen2.5-7B (FP32)$^{\dagger}$ & 340 & 45 & 41 & 36 & 35.25 & 26 & 178.99 & $[-12,0]$ & $[-8.75,7.17]$ & $[1,20]$\\
Mistral-7B (BF16) & 290 & 110 & 53.5 & 68 & 69.25 & 37 & 28.27 & $[-3.5,32.5]$ & $[-14.25,17]$ & $[13.25,49.25]$\\
OLMo-2-7B (BF16)$^{\ddagger}$ & 301 & 98 & 53.33 & 69.67 & \textemdash & 36 & \textemdash & $[0.83,32.33]$ & \textemdash & $[19.67,48.67]$\\
\bottomrule
\end{tabular}\end{adjustbox}
\caption{Choice-order audit on the same 400 ARC-Challenge questions. Counts average four rotations, and intervals are in confirmed failures, adjusted over six contrasts per row. Original scoring and single-prompt confirmation are charged to every method. $^{\dagger}$Post-hoc repeat, below the planned number of development events and descriptive. $^{\ddagger}$Six rotations, no Fitted arm, and adjustment over three contrasts; its search clock is given in Appendix~\ref{app:arc-queue}. Appendix Table~\ref{tab:arc-all-contrasts} includes Pythia and all paired contrasts. The RR $-$ Direct estimate changes sign across models.}\label{tab:arc-main}
\end{table*}

\subsection{Changing the Order of Answer Choices}
\label{sec:arc-order}

\paragraph{Setup.}
We use 400 ARC-Challenge questions \citep{clark2018arc}. We permute the four choices and map each predicted letter back to its answer text. For each original, we use 15 of the 23 nonidentity permutations, chosen before seeing any model's answer. The rankers are fitted on 160 other questions, and ten more set the batch size and clock. Fitted uses five forward features. Gradient adds a derivative, which takes three backward passes per question, one per independent letter-score contrast.

\paragraph{Larger Transformers.}
At 7B, too, Fitted is not shown to confirm more failures than RR (Table~\ref{tab:arc-main}). On Mistral-7B-Instruct-v0.3 \citep{mistral2024instructv03} the interval is wide, $[-14.25,17]$, even with 110 affected questions. On Qwen2.5-7B, contrasts with RR are descriptive (Appendix~\ref{app:arc-order}). The point estimates favor Direct over RR there at both precisions and RR on Mistral, but all three RR $-$ Direct intervals include zero. On OLMo-2-1124-7B-Instruct \citep{olmo2025olmo2}, the interval for RR over Direct excludes zero (Appendix Table~\ref{tab:fresh-arc-deadline}). Every RR $-$ Gradient interval in Table~\ref{tab:arc-main} is above zero.

\paragraph{Batch shape and precision.}
In BF16, batch shape alters 116 original Pythia answers and five Qwen answers, and on Mistral it alters an edited answer on 25 of 110 affected questions (Appendix~\ref{app:arc-strong}). Without the Qwen questions where an original or edited answer varies, confirmations fall from 35.5, 31 and 11 to 17, 12 and 4 for Direct, Fitted and Gradient. After seeing the Pythia count, we repeated the Pythia and Qwen audits on the same questions in FP32, where single and batched forwards give the same 6,000 edited winners on each model (Appendix Table~\ref{tab:arc-precision}).

Neither FP32 repeat separates Fitted from RR. On Pythia both find all 92 affected questions. Pythia is also below the 25\% uniform-guess reference, with 89 of 400 correct in BF16 (22.25\%) and 92 in FP32 (23\%), and every correct answer changes under at least one permutation. For Qwen, only 19 of 146 correct development answers change, below our 20-event threshold, so that repeat is descriptive. Fitted confirms more than Gradient there ($[2.75,17.5]$, adjusted over four contrasts; Appendix Table~\ref{tab:fresh-comqa}), but its interval against Direct includes zero (Appendix Table~\ref{tab:arc-all-contrasts}).

\subsection{A First-Sweep Condition}

A complete scan costs $c_D$ per query and a first round-robin edit costs $c_R$. Let $p$ be the fraction of queries that are affected, and $h$ the fraction of those that change at the first unranked edit. If a complete scan detects every affected query, the expected yields per second are $p/c_D$ and $ph/c_R$. Round robin therefore has the higher yield over a first sweep when its hit rate exceeds the cost ratio:
\begin{equation}
h>c_R/c_D.
\label{eq:first-pass-audit}
\end{equation}

\begin{figure}[t]
\centering
\includegraphics[width=\columnwidth]{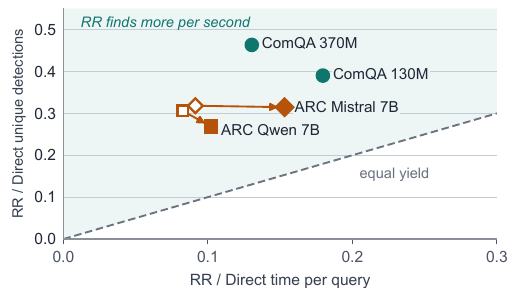}
\caption{Round robin (RR) relative to Direct over a full first sweep of the same questions. Filled points use measured detections and elapsed times. Open ARC points use the exhaustive-reference hit fraction and forward-only time. Arrows account for batching and singleton confirmation. All four checkpoints lie above the diagonal (shaded), where RR finds more failures per second, but only over this first sweep.}
\label{fig:break-even-edit}
\end{figure}

\paragraph{The condition holds where we measured it.}
Over a full first sweep, RR confirms more failures per second on all four timed checkpoints (Appendix Table~\ref{tab:break-even-clocks}, Figure~\ref{fig:break-even-edit}). On the original ComQA panels the first edit catches 16/41 and 19/41 affected queries at 130M and 370M, at 0.18/0.13 of the cost of checking all edits. On BF16 ARC, a batched scan can miss an edit that changes the singleton answer, so we use confirmed counts. The RR-to-Direct count ratios (0.268 on Qwen and 0.315 on Mistral) exceed the time ratios with singleton checks (0.102 and 0.153; Appendix~\ref{app:sweep}).

\paragraph{It does not settle the deadline comparison.}
On all four of these panels the deadline interval for RR minus Direct includes zero (Tables~\ref{tab:rr-control} and~\ref{tab:arc-main}). The condition contains no ranker and assumes that both sweeps see the same question mix. With a finite queue, Direct eventually runs out of untouched questions, while RR can spend more of the clock on unresolved queries, whose later edits may have a different chance of changing the answer.

\section{Discussion}
\label{sec:discussion}

\paragraph{What a forecast is worth.}
A forecast can be informative without being shown to improve an audit. The contrast derivative calls flips more accurately than the target derivative on controlled Mamba-1 swaps (Figure~\ref{fig:heldout-flips}), and the original margin alone finds more LAMBADA flips than uniform selection (Table~\ref{tab:natural-survival}). A fitted first edit finds more failures than an unranked one on Mistral-7B ($[2,29]$) and, in count, in five of six other comparisons (Table~\ref{tab:ranking-pays}). By a deadline, however, a fitted edit order is not shown to confirm more failures than RR: Fitted minus RR includes zero in all 11 rows of Tables~\ref{tab:rr-control} and~\ref{tab:arc-all-contrasts}. This result covers one deadline rule and a shared forecast-ordered queue, with several panels near their ceiling and a wide interval on Mistral-7B, where room remains. RR minus Direct excludes zero in only four of 12 comparisons (those rows and OLMo-2), at least two of them post hoc.

\paragraph{Revisits and the cost of a forecast.}
Revisits help RR catch up. On the original 130M and 370M ComQA panels they add 16 and 17 failures, bringing RR's totals close to Fitted's (Table~\ref{tab:rr-control}). Gradient's shortfall against RR need not come only from its backward pass: the derivative is not shown to improve the first choice even without a clock.

\paragraph{How the query queue matters.}
Affected questions at the head of the queue favor Direct. In our one queue study, random orders move the RR-minus-Direct gap from $-2.75$ to $+10$. In the BF16 audit of Table~\ref{tab:arc-main}, the first 100 questions in the shared risk order contain 33/49 affected Qwen and 40/110 affected Mistral questions. Scanning all their edits, Direct finds 31 of its 35.5 Qwen failures there. RR visits all 400 questions on both models, and revisits add 21 Qwen and 34 Mistral failures.

\FloatBarrier
\section{Conclusion}
The margin flags likely flips on LAMBADA without a backward pass, and the contrast derivative helps forecast controlled swaps on Mamba-1. Ordering queries by a forecast brought affected questions forward on the one checkpoint with a random-order control. Ordering edits finds more failures at the first edit on Mistral-7B, and in count in five of six other comparisons, but is not shown to confirm more than an unranked order under our one deadline rule. Whether a derivative repays its cost on natural edits, or a ranked edit order helps under other deadline rules, remains open. Compare edit rankers with unranked round robin and batch-tuned Direct on the same clock and queue.
\label{pg:main-end}

\FloatBarrier
\clearpage
\section*{Limitations}
\label{sec:limitations}

\paragraph{Models and tasks.}
Model and task coverage is limited, and it differs across comparisons. The controlled and grammatical swaps cover only Mamba-1, whereas the LAMBADA and initial ComQA comparisons cover two Mamba-1 models, one Mamba-2 model and one Pythia model. The fresh ComQA panel adds Qwen2.5-7B-Instruct, and third-wording ComQA adds two post-hoc 7B panels. ComQA has more affected queries at 1.4B and below than at 7B. The 7B panels have too few confirmed changes for a precise comparison, and batch shape changes some returns (Appendix~\ref{app:rr-comqa}). Likewise, the RACE-High \citep{lai-etal-2017-race} and CommonsenseQA \citep{talmor-etal-2019-commonsenseqa} development panels yielded too few failures at these sizes for a well-powered comparison.

All contrasts are within a checkpoint, since model size, training data and prompt format vary across checkpoints. The primary Pythia and Qwen ARC comparison uses BF16 on L40S GPUs. Two follow-ups hold the ARC questions fixed. The OLMo-2 BF16 run refits the rankers, and the FP32 repeat changes the precision (Appendix~\ref{app:arc-order}).

\paragraph{Scope of the deadline comparison.}
The comparison of the fitted order with round robin under a deadline is narrow. It tests only the order of edits within a query, under one deadline rule, on a shared queue whose query order is set by a forecast. In the matched ComQA controls only the rule that orders by original margin alone (Raw margin in Appendix Table~\ref{tab:rr-forward}) has a different queue. On some panels round robin already confirms all or nearly all affected queries, which leaves a ranked order little room. Where room remains the intervals can be wide, as on Mistral-7B ($[-14.25,17]$ failures), so we do not show that the two orders are equivalent. The effect of query order is measured on one checkpoint, Qwen2.5-7B on ARC, with no paired interval for the change within Direct or round robin alone. Batching differs too: ComQA batches edits within queries, and ARC also batches across questions.

Part of this evidence is post hoc. We added the round-robin arm after the first ComQA audits. The four-arm comparison on the fresh ComQA panel, the first-edit comparison on the original ComQA panel and the FP32 repeat on ARC are also post hoc. Separately, on Pythia and Qwen ARC, the round-robin and single-edit comparisons are descriptive (Appendices~\ref{app:audit-map} and~\ref{app:faq-forecast}).

The intervals are conditional. Some queries among the 240 new targets share distractors, and the intervals condition on these distractors, the fitted rules and the observed schedules. The initial timed comparisons also reuse 200 queries, and revisiting unresolved cases can yield a different return from visiting new queries.

\paragraph{Edits and scoring.}
The edits do not all preserve a known answer equally well. The cloze and grammar studies assume a known target, and substituting a word in LAMBADA can change the intended ending. ComQA preserves the annotated answer, but paraphrases can vary in specificity. For example, one cluster pairs a question about the first \emph{Twilight} film with one about an epilogue. Repeating the canonical question in the context may also favor lexical matching. Gradient uses approximate embedding alignment for unequal lengths, although confirmation evaluates the actual text. The ARC study measures choice-order sensitivity under letter scoring. It does not estimate free-response accuracy.

\paragraph{Recall probes.}
The recall probes do not separate optimization effects from representational limits. The $+5$ forget bias and clipping at $1-10^{-6}$ favor saturation, and the training-budget response leaves optimization and capacity entangled. We lack a matched hyperparameter sweep that would separate them. The small recurrence binds a single key and uses separate write and forget gates. We use five seeds per length and eight at the boundary lengths. The fixed-key probe uses 30 prompts of 512 tokens and one 130M model. The larger timestep on the inserted span may reflect its novelty in repeated text. The layer--token spreads do not account for clustering by context.

\paragraph{Theory.}
Our estimates do not certify that an answer is stable under an edit. The kernel describes one scan with its gates fixed, and a stability guarantee from a quadrature estimate along the full edit path requires a separate numerical error bound.

\section*{Ethical Considerations and Compute}
We audit outputs on public English benchmarks. Changing a passage can legitimately change its answer. Reported failures condition on a correct original and an edit designed to preserve the reference answer. Ranking edits by their chance of changing an answer could also help someone search for adversarial inputs; our edits are limited to rewordings, reorderings and substitutions on public benchmarks. Clocks distinguish shared original scoring from method-specific search. The earlier matched follow-ups used 2.18 billable single-GPU hours. The matched ComQA reruns and Mistral shape check account for 1.72 hours, and four first-sweep clocks for 0.46 hours.

\section*{Use of AI Assistance}
An AI assistant helped implement and run the additional controls, check reported values against experiment records, and edit the manuscript. The ARC follow-up replay code and summaries are in \texttt{p39-arc-queue.zip}.

\begingroup
\emergencystretch=1em
\bibliography{persistence_not_recall_references}
\endgroup
\clearpage
\appendix
\onecolumn
\raggedbottom

\section{Extended Related Work and Diagnostic Map}
\label{app:related}

We first give the state-space background to Section~\ref{sec:related_work}. Structured SSMs use linear dynamical systems to obtain recurrent and convolutional views of the same sequence transformation \citep{gu2020hippo,gu2021efficiently,gupta2022diagonal,gu2022parameterization,fu2023hungry,smith2023s5,mehta2023gss,poli2023hyena}. Mamba makes $\Delta_t$, $B_t$, and $C_t$ input-dependent \citep{gu2023mamba,cirone2024theoretical}, and Mamba-2 exposes state-space duality with semiseparable matrices \citep{dao2024mamba2}, complementing attention's content-addressed path \citep{vaswani2017attention}.

We next collect work on recall, on Mamba's internal factors and on related architectures and benchmarks. Recall limits appear across empirical and formal studies \citep{arora2024zoology,arora2024based,jelassi2024repeat,merrill2024illusion,sarrof2024expressive}, qualified by constructive and initialization results \citep{huang2025selectivity,trockman2024mimetic}. Work on Mamba's unrolled factors and state dynamics includes LongMamba \citep{ye2025longmamba}, Hidden Attention \citep{ali2025hidden}, LaTIM \citep{pitorro2025latim}, MambaLRP \citep{jafari2024mambalrp}, Stuffed Mamba \citep{chen2024stuffed}, continuous-depth analyses \citep{vo2025demystifying}, and exact mode decompositions \citep{bhattacharya2026instrument}. Mechanistic studies highlight Gather-and-Aggregate heads \citep{bick2025gather}, short-convolution induction \citep{arora2025mechanistic}, state auto-encoders \citep{hossain2025characterizing}, local shortcuts \citep{you2025shortcuts}, and attention rollout/flow \citep{abnar2020quantifying}. Related work also covers hybrid architectures \citep{lieber2024jamba,zancato2024bmojo,zhan2025overcoming,horbatko2026sessa} and long-context benchmarks \citep{tay2020long,liu2024lost,mohtashami2023landmark,hsieh2024ruler}. Table~\ref{tab:level_map} maps our four Mamba levels to their Transformer counterparts.

\begin{table}[H]
\centering
\footnotesize
\setlength{\tabcolsep}{3pt}
\begin{adjustbox}{max width=\linewidth}
\begin{tabular}{@{}p{0.20\columnwidth}p{0.35\columnwidth}p{0.39\columnwidth}@{}}
\toprule
Level & Mamba quantity & Transformer counterpart \\
\midrule
1. Modal persistence & $\phi_{i,j}(t,s)$, Lemma~\ref{lem:eigenvalue_dynamics} & none of its own; one factor of the kernel \\
2. Realized transfer & $K_{t,s}$ \citep{ali2025hidden,zimerman2025explaining}, $K_{t,s}x_s$ & attention weight $\times$ value norm \citep{kobayashi2020attention} \\
3. Task-directed & $T^{v,j}_{t,s}$, Theorem~\ref{thm:selective_krylov} & contrastive / logit attribution \citep{yin2022interpreting,ferrando2023explaining} \\
4. Path-integrated & Eq.~\eqref{eq:path_integral}, Theorem~\ref{thm:pathwise_transfer} & integrated gradients \citep{sundararajan2017axiomatic}; patching and knockout, cited here in their Mamba applications \citep{sensharma2024locating,endy2025knockout} \\
\bottomrule
\end{tabular}
\end{adjustbox}
\caption{Our four Mamba diagnostic levels (rows), with the Mamba quantity at each level and its Transformer counterpart (columns). Only modal persistence has no counterpart of its own; it is one factor of the kernel.}
\label{tab:level_map}
\end{table}

\section{Full Proofs and Theoretical Extensions}
\label{app:proofs}
\setcounter{theorem}{0}\setcounter{lemma}{0}\setcounter{proposition}{0}
\renewcommand{\thetheorem}{\thesection.\arabic{theorem}}
\renewcommand{\theHtheorem}{\thesection.\arabic{theorem}}%
\renewcommand{\thelemma}{\thesection.\arabic{lemma}}
\renewcommand{\theproposition}{\thesection.\arabic{proposition}}
\setcounter{definition}{0}\setcounter{corollary}{0}
\renewcommand{\thedefinition}{\thesection.\arabic{definition}}
\renewcommand{\thecorollary}{\thesection.\arabic{corollary}}

This appendix derives the kernel in Equation~\eqref{eq:status-kernel}, bounds how long a state persists, and shows why persistence does not determine the answer. It ends with the proof of Theorem~\ref{thm:pathwise_transfer} and some extensions. For a fixed input $x_1,\ldots,x_t$, the recurrent part of a Mamba layer has the form
\begin{align}
h_t &= \Abar_t h_{t-1}+\Bbar_t x_t, \label{eq:intro_h}\\
y_t &= C_t h_t. \label{eq:intro_y}
\end{align}
Here $h_t$ is the state and $y_t$ the scan output. The map $\Bbar_t$ writes the input into the state, $\Abar_t$ propagates the previous state and $C_t$ reads the result. Let $\Phi(t,s)=\Abar_t\cdots\Abar_{s+1}$ for $t>s$. The map from the input at $s$ to the output at $t$, with these matrices held fixed, is the kernel of Section~\ref{sec:theory}:
\begin{equation}
 K_{t,s}=C_t\Phi(t,s)\Bbar_s.
 \label{eq:intro_krylov}
\end{equation}

A signal that persists in the state need not affect the answer. In a stable time-invariant recurrence, an eigenvalue near one permits a signal to persist \citep{orvieto2023resurrecting}. In Mamba, the same timestep that reduces a token's one-step eigenvalue can strengthen the write at that token (see \citealp{ye2025longmamba,benkish2025decimamba}). Moreover, the transition product in \eqref{eq:intro_krylov} begins \emph{after} the write. A slowly decaying mode is of little help if the source never excites it or the query never reads it. A similar difficulty arises in interpreting attention weights \citep{jain2019attention,wiegreffe2019attention,jacovi2020towards}. Decay supplies just one factor of Mamba's implicit attention kernel \citep{ali2025hidden,zimerman2025explaining}.

\subsection{How Long Does the State Persist?}
\label{sec:eigenvalue_dynamics}

We first bound how long a perturbation of the state can survive. For a fixed input sequence, channel $i$ and mode $j$, the scan including the local skip term is
\begin{align}
h_{t,i,j} &= \bar a_{t,i,j}h_{t-1,i,j}+\bar b_{t,i,j}x_{t,i},\label{eq:ssm_recurrence_h}\\
y_{t,i} &= \sum_j C_{t,i,j}h_{t,i,j}+D_i x_{t,i},\label{eq:ssm_recurrence_y}\\
\bar a_{t,i,j} &= \exp(\Delta_{t,i}A_{i,j}).\label{eq:discrete_transition}
\end{align}
Training fixes $A_{i,j}<0$. The input determines the positive timestep $\Delta_{t,i}$ and the write and read maps. We set $\Phi(s,s)=I$.

\begin{lemma}[Modal persistence]
\label{lem:eigenvalue_dynamics}
Write $\tau_i(t,s)=\sum_{k=s+1}^t\Delta_{k,i}$. The diagonal entry of $\Phi(t,s)$ for mode $(i,j)$ is
\begin{equation}
 \phi_{i,j}(t,s)=\exp\!\left(A_{i,j}\tau_i(t,s)\right).
 \label{eq:mamba_mode_eigenvalue}
\end{equation}
For $t>s$, $\norm{\Phi(t,s)}_2=\max_{i,j}\phi_{i,j}(t,s)<1$.
\end{lemma}

The decay of a mode between $s$ and $t$ therefore depends on the elapsed selective time $\tau_i(t,s)$. The timestep also scales the write: Mamba uses $\bar b_{t,i,j}=\Delta_{t,i}B_{t,j}$ \citep{ye2025longmamba,benkish2025decimamba}. Substituting \eqref{eq:discrete_transition} expresses this write through the decay at the same token:
\begin{equation}
 \bar b_{t,i,j}=\frac{-\log\bar a_{t,i,j}}{|A_{i,j}|}B_{t,j}.
 \label{eq:write_decay}
\end{equation}
Zero-order hold would instead give $(1-\bar a_{t,i,j})B_{t,j}/|A_{i,j}|$. At fixed $B_{s,j}$, a larger $\Delta_{s,i}$ increases the write gain and attenuates the preceding state, but the signal just written encounters its first decay only at $s+1$.

The next theorem turns this decay into a bound on how long a perturbation can last. We perturb the state after the write at $s$ and hold the subsequent scan fixed, so $\delta h_t=\Phi(t,s)\delta h_s$. For a tolerance $\varepsilon$, let $H_\varepsilon^{\rm hid}$ be the supremum of lags at which the upper bound in \eqref{eq:uniform_contraction} exceeds $\varepsilon$.

\begin{theorem}[Hidden-state horizon]
\label{thm:naive_horizon}
Along any realized input sequence,
\begin{equation}
 \norm{\delta h_t}_2\le
 \left(\max_{i,j} e^{A_{i,j}\tau_i(t,s)}\right)\norm{\delta h_s}_2.
 \label{eq:uniform_contraction}
\end{equation}
Suppose $\Delta_{k,i}\ge\Delta_{\min}>0$ at all intervening positions and set $a_\star=\max_{i,j}A_{i,j}<0$. The right side is at most $e^{a_\star\Delta_{\min}(t-s)}\norm{\delta h_s}_2$. For $0<\varepsilon<\norm{\delta h_s}_2$,
\begin{equation}
 H_\varepsilon^{\rm hid}
 \le \frac{\log(\norm{\delta h_s}_2/\varepsilon)}{|a_\star|\Delta_{\min}}.
 \label{eq:horizon_bound}
\end{equation}
With $\bar\lambda=e^{a_\star\Delta_{\min}}$, this gives $O(1/|\log\bar\lambda|)$ for fixed tolerance and source norm.
\end{theorem}

Softplus alone imposes no positive lower bound on the timestep \citep{huang2025selectivity}. The uniform bound therefore requires an input class for which such a floor holds.

\subsection{What Reaches the Answer?}
\label{sec:selective_krylov}

Survival in the state is only one part of the path to an answer. We now include the write at the source and the read at the query.

\begin{definition}[Realized transfer]
\label{def:krylov}
Fix $\Delta,B,C$ at their values on the original sequence. For $s<t$ the transfer kernel is $K_{t,s}=C_t\Phi(t,s)\Bbar_s$. The contribution of the source to the scan output is $q_{t,s}=K_{t,s}x_s$.
\end{definition}

This kernel can vanish even when the state persists. Suppose the source writes to the first of two modes and the query reads the second. Then $K_{t,s}=0$ even if the first mode decays arbitrarily slowly (Proposition~\ref{prop:eigen_not_cert}). More generally, a change of state coordinates leaves $K_{t,s}$ unchanged because the transformations cancel between the write and read maps (Proposition~\ref{prop:conditioning}).

To measure the effect on a particular decision, let $D_t$ be a linear decoder, distinct from the skip coefficient $D_i$. Write $z_t=b_{t,s}+D_tK_{t,s}x_s$ for the logits, collecting the remaining terms in $b_{t,s}$. For target $v$ and competitor $j$, the source's direct contribution to the contrast is
\begin{equation}
 T_{t,s}^{v,j}=(e_v-e_j)^\top D_tK_{t,s}x_s,
\end{equation}
where $e_v$ and $e_j$ are coordinate vectors.

\begin{theorem}[Sufficient transfer for recall]
\label{thm:selective_krylov}
With the gates fixed, $\norm{D_tK_{t,s}x_s}_2\le\norm{D_tK_{t,s}}_2\norm{x_s}_2$ and
\[
 z_{t,v}-z_{t,j}=b_{t,s,v}-b_{t,s,j}+T_{t,s}^{v,j}.
\]
Hence $D_tK_{t,s}=0$ rules out a direct source contribution. The decoder predicts $v$ whenever
\begin{equation}
 \min_{j\ne v}T_{t,s}^{v,j}>
 \max_{j\ne v}(b_{t,s,j}-b_{t,s,v}).
 \label{eq:margin_sufficient}
\end{equation}
A large $\norm{K_{t,s}}$ is neither necessary nor sufficient for \eqref{eq:margin_sufficient}.
\end{theorem}

In particular, the horizon for a positive contribution to every answer contrast can be zero even as $H_\varepsilon^{\rm hid}$ grows without bound (Appendix~\ref{app:proof_recoverability}, Corollary~\ref{cor:recoverability_horizon}).

\subsection{Proof of Lemma~\ref*{lem:eigenvalue_dynamics}}
\label{app:proof_exact_product}
\begin{proof}
In a fixed channel and mode the transition factors are scalars. Their product is
\[
\prod_{k=s+1}^{t}\exp(\Delta_{k,i}A_{i,j})=\exp\left(A_{i,j}\sum_{k=s+1}^{t}\Delta_{k,i}\right).
\] The flattened transition is positive diagonal, so its Euclidean operator norm is its largest diagonal entry, strictly below $1$ since $A_{i,j}<0$ and $\Delta_{k,i}>0$ for $t>s$.
\end{proof}

\subsection{Proof of Theorem~\ref*{thm:naive_horizon}}
\label{app:proof_horizon}
\begin{proof}
Applying Lemma~\ref{lem:eigenvalue_dynamics} to $\delta h_s$ gives Equation~\eqref{eq:uniform_contraction}. If $\Delta_{k,i}\ge\Delta_{\min}$, then $\tau_i(t,s)\ge\Delta_{\min}(t-s)$ and $e^{A_{i,j}\tau_i(t,s)}\le e^{a_\star\Delta_{\min}(t-s)}$. Solving $e^{a_\star\Delta_{\min}H}\norm{\delta h_s}_2>\varepsilon$ for $H$ gives Equation~\eqref{eq:horizon_bound} as a real-valued upper bound. If $B$ denotes the right side of that equation, the strict inequality requires $H<B$. Hence an integer lag is at most $\lceil B\rceil-1$, including when $B$ is an integer. No lag qualifies if $\varepsilon\ge\norm{\delta h_s}_2$.
\end{proof}

\subsection{An unrecoverable persistent mode}
\label{app:proof_counterexample}
A mode can persist for as long as we like and still contribute nothing to the output.
\begin{proposition}[A persistent Mamba-compatible mode need not be recoverable]
\label{prop:eigen_not_cert}
Fix any lag $L\ge1$, any $p\in(0,1)$ arbitrarily close to one, and any $q\in(0,p]$. There is a two-mode diagonal selective scan satisfying Equation~\eqref{eq:discrete_transition} with $\Phi(t,s)=\operatorname{diag}(p,q)$, $\norm{\Phi(t,s)}_2=p$, and zero source-to-output transfer $C_t\Phi(t,s)\Bbar_s=0$.
\end{proposition}
\begin{proof}
Set every intervening timestep to $1$, $A=L^{-1}\operatorname{diag}(\log p,\log q)$, $\Bbar_s=e_1$, and $C_t=e_2^\top$. Then $\Phi(t,s)=\operatorname{diag}(p,q)$ with norm $p$, while $C_t\Phi(t,s)\Bbar_s=e_2^\top\operatorname{diag}(p,q)e_1=0$. Swapping $e_1,e_2$ gives a slow mode that is read but never written.
\end{proof}

\subsection{State-coordinate invariance}
\label{app:proof_invariance}
The transfer kernel does not depend on the coordinates chosen for the state, whereas the norm of the transition product does.
\begin{proposition}[State-coordinate invariance]
\label{prop:conditioning}
Let $S$ be any invertible change of hidden-state coordinates ($\Abar_k'=S\Abar_kS^{-1}$, $\Bbar_s'=S\Bbar_s$, $C_t'=C_tS^{-1}$). Then $\Phi'(t,s)=S\Phi(t,s)S^{-1}$, while $K_{t,s}'=C_t'\Phi'(t,s)\Bbar_s'=K_{t,s}$. Thus eigenvalues and input--output transfer are coordinate invariant, whereas $\norm{\Phi(t,s)}_2$ and factorwise bounds need not be.
\end{proposition}
\begin{proof}
Adjacent $S^{-1}S$ factors cancel in $\Phi'(t,s)=S\Phi(t,s)S^{-1}$ and in $K'_{t,s}=C_t S^{-1}S\Phi(t,s)S^{-1}S\Bbar_s=K_{t,s}$. Similarity preserves eigenvalues. For a norm comparison take $M=\operatorname{diag}(p,q)$ with $p\ne q$ and let $S$ have ones on the diagonal, entry $c$ above it and zero below it. Then $SMS^{-1}$ has entry $c(q-p)$ above the diagonal. Its operator norm grows without bound as $|c|$ grows, with $M$ fixed.
\end{proof}

\subsection{Proof of Theorem~\ref*{thm:selective_krylov}}
\label{app:proof_transfer_hierarchy}
\begin{proof}
Submultiplicativity yields $\norm{D_tK_{t,s}x_s}_2\le\norm{D_tK_{t,s}}_2\norm{x_s}_2$, and subtracting logits gives $z_{t,v}-z_{t,j}=(b_{t,s,v}-b_{t,s,j})+T_{t,s}^{v,j}$. Under Equation~\eqref{eq:margin_sufficient}, every margin is positive so $v$ is the unique argmax. Take a rank-one $K_{t,s}$ of arbitrarily large norm and a decoder mapping its range into the span of the all-ones logit vector. Every contrast contribution is then zero. A tied baseline fails the strict inequality. Conversely, when $b_{t,s,v}>\max_{j\ne v}b_{t,s,j}$, even $K_{t,s}=0$ satisfies Equation~\eqref{eq:margin_sufficient}.
\end{proof}

\subsection{Task-conditioned recoverability horizon}
\label{app:proof_recoverability}
The same construction separates the hidden-state horizon from a horizon defined by the answer contrast.
\begin{corollary}[Task-conditioned recoverability horizon]
\label{cor:recoverability_horizon}
For $\eta>0$, define $H_{\eta}^{\mathrm{task}}(s;v)=\max\{t-s:\min_{j\ne v}T_{t,s}^{v,j}>\eta\}$ (with $\max\emptyset=0$). No nontrivial lower bound on $H_{\eta}^{\mathrm{task}}$ follows from $H_{\varepsilon}^{\mathrm{hid}}$ alone; $H_{\eta}^{\mathrm{task}}$ can be zero while $H_{\varepsilon}^{\mathrm{hid}}$ grows without bound.
\end{corollary}
\begin{proof}
Extend the construction of Proposition~\ref{prop:eigen_not_cert} to arbitrarily long inputs with unit timesteps and $C_t=e_2^\top$ for every $t>s$. Then $K_{t,s}=0$ and $T_{t,s}^{v,j}=0$ at every later query. Thus $H_{\eta}^{\mathrm{task}}(s;v)=0$. Start a perturbation of norm greater than $\varepsilon$ along $e_1$. At lag $m$ its magnitude is $p^{m/L}\norm{\delta h_s}_2$. For any chosen $m$ we can take $p$ close enough to one to keep this quantity above $\varepsilon$.
\end{proof}

\subsection{Proof of Theorem~\ref*{thm:pathwise_transfer}}
\label{app:proof_pathwise}
\begin{proof}
Let $f(\alpha)=g_{v,j}(E(\alpha))$. By continuous differentiability and the chain rule, $f'(\alpha)=\langle\nabla_{E_S}g_{v,j}(E(\alpha)),\delta_S\rangle$. The fundamental theorem of calculus yields Equation~\eqref{eq:path_integral}, and Cauchy--Schwarz inside the integral yields Equation~\eqref{eq:path_bound}. If the bound in \eqref{eq:path_bound} is below $g_{v,j}(E)$ for all $j\ne v$, then $|g_{v,j}(E')-g_{v,j}(E)|<g_{v,j}(E)$, every contrast stays positive and the argmax cannot change.
\end{proof}

\subsection{Non-diagonal extensions and saturation}
The horizon bound extends beyond diagonal transitions. Suppose $\norm{\Phi(t,s)}_2\le C_A\bar\lambda^{t-s}$ with $C_A\ge1$ and $0<\bar\lambda<1$. For $0<\varepsilon<\norm{\delta h_s}_2$, the same argument gives
\[
 H_\varepsilon^{\rm hid}\le
 \frac{\log(C_A\norm{\delta h_s}_2/\varepsilon)}{|\log\bar\lambda|}.
\]
If all transitions share a diagonalizing basis $V$, their product satisfies
\[
 \norm{\Phi(t,s)}_2\le\kappa_2(V)\max_i\prod_{k=s+1}^{t}|\lambda_i(\Abar_k)|.
\]
The eigenvalues here are indexed in the common basis. Equality holds for the diagonal scan with $V=I$. Unrolling the recurrence including the skip term gives
\[
 y_t=C_t\Phi(t,0)h_0+\sum_{s=1}^{t}C_t\Phi(t,s)\Bbar_s x_s +D x_t .
\]
This expansion takes the realized coefficients as fixed. By contrast, the full-model Jacobian $K^{\eetwoe}_{t,s}=\partial z_t/\partial E_s$, with $z_t$ and $E$ as in Section~\ref{sec:theory}, also differentiates through the writes, convolutions and gates. Finally, a maximum taken over many channels, layers and modes lets a single slow mode determine the statistic even when it contributes nothing to the answer.

\section{Controlled Recurrence and Fixed-Key Probe Details}
\label{app:controlled}

\begin{figure}[H]
\centering
  \includegraphics[width=\textwidth]{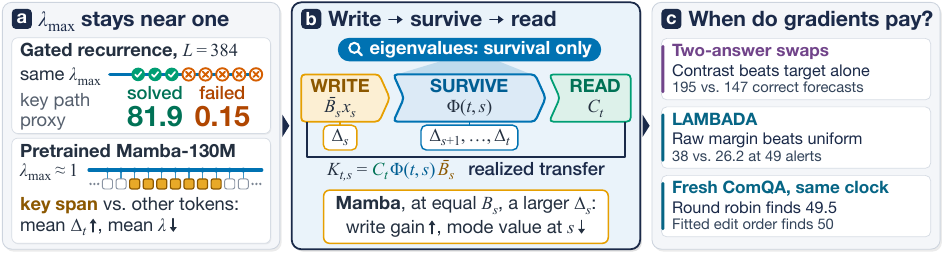}
  \caption{From persistence to a confirmed change. (a) All eight length-384 runs reach the largest-gate ceiling. The readout proxy separates solved and failed runs. (b) Source information must be written, propagated and read. (c) On Mamba-1 130M, the contrast derivative helps the sign forecast, raw margin helps prioritize LAMBADA edits, and round-robin scheduling nearly matches the fitted edit order in the four-forward-run comparison on 240 fresh ComQA targets.}
\label{fig:diagnostic_hierarchy}
\end{figure}

This appendix supports Section~\ref{sec:exp_rung12}. It reports the delayed-recall runs of a small gated recurrence and the inserted-key probes on Mamba-1 130M; Figure~\ref{fig:diagnostic_hierarchy} places them beside the later forecasting and audit results.

\paragraph{Delayed recall.}
We train a one-layer gated diagonal recurrence with 66.5k parameters to recall one of 64 keys. In a sequence of length $L$, the key and query occupy the first and last positions. Identical padding fills the intervening positions. We clip the forget gates at $1-10^{-6}$ and use the largest gate $\lmax$ to estimate a horizon $H_\lambda=\log(.05)/\log\lmax$.

Across five seeds, accuracy is $1.00$ through $L=256$, $0.423\pm0.527$ at $L=384$ and $0.016\pm0.003$ at $L=512$, close to chance. Yet the estimated horizon exceeds the actual delay $d=L-1$ by factors of 7,719 and 1,879 at the last two lengths (Table~\ref{tab:spectral_gap_stress}).

We repeat the comparison with eight seeds at each of $L\in\{256,384,512\}$. At length 384 all eight runs reach $\lmax=0.999999$, including five that fail. We next propagate the key's write to the query and measure its magnitude after readout, accounting for the normalization gain described below. This proxy is at least 39.98 in all 11 solved runs and at most .299 in all 13 failures. Table~\ref{tab:rung12_summary} gives the means at length 384. Across the 24 runs, larger mean gates accompany lower accuracy ($r=-.968$). Slow forgetting during identical padding could contribute to this association, and the larger training budget improves the length-512 result (Table~\ref{tab:budget_control_512}).

\begin{table}[H]
\centering
\footnotesize
\setlength{\tabcolsep}{3.5pt}
\begin{adjustbox}{max width=\linewidth}
\begin{tabular}{@{}lrr@{}}
\toprule
Delayed recall, $L=384$ & Solved & Failed\\
\midrule
$\lmax$ & $0.999999$ & $0.999999$\\
$\lmean$ & $0.25$--$0.33$ & $0.87$--$0.91$\\
Readout proxy & $81.9$ & $0.15$\\
\midrule
Mamba-130M, 30 prompts & Needle & Context\\
\midrule
$\lmax$ & $0.999990$ & $0.999997$\\
$\lmean$ & $0.480$ & $0.556$\\
Mean timestep & $0.126$ & $0.102$\\
Gradient transfer & $74.46$ & $5.22$\\
\bottomrule
\end{tabular}
\end{adjustbox}
\caption{Persistence and transfer on controlled recall and inserted text. Gradient transfer averages unsigned per-position norms within spans and then within prompts. The comparator is a matched random span. The probe details below give spreads and masking controls. Solved and failed runs share $\lmax$ but differ in $\lmean$ and in the readout proxy.}

\label{tab:rung12_summary}
\end{table}

\paragraph{A key in natural text.}
We insert ``The secret key is 12345'' at three positions in each of ten texts. We examine 24 layers of \texttt{state-spaces/mamba-130m-hf} on the resulting 30 prompts of 512 tokens. Both the inserted span and the surrounding text have maximum transitions near one (Table~\ref{tab:rung12_summary}). On the inserted span the mean timestep is larger and the mean transition smaller. At fixed continuous decay their relationship is monotone by construction.

The unsigned gradient norm through the full model is 14.27 times as large on the inserted span as on a random span of equal length. Replacing the span with ``the'' tokens lowers the key logit by .60 on average. The model recovers the key on 25 of 30 intact prompts (83.3\%). These measurements locate the source but do not tell us which alternative would win after an edit.

\paragraph{Controlled delayed-recall protocol.}
We place one of 64 keys at position $0$, a padding token at each position from $1$ through $L-2$ and a query at $L-1$. This gives a vocabulary of 66 tokens. The selective recurrence has 66.5k parameters and embeds each token as a vector $u_t$ of width 128. It updates the state according to
\[
 h_t=f_t\odot h_{t-1}+w_t\odot v_t,\qquad
 v_t=\tanh(W_v u_t+c_v).
\]
The forget gate $f_t=\sigma(W_f u_t+c_f)$ has bias $5.0$ and is clipped to $[10^{-4},1-10^{-6}]$. The write gate $w_t=\sigma(W_w u_t+c_w)$ has bias $-0.5$. LayerNorm and a linear readout follow the recurrence. Unless otherwise specified, we train for 1,800 AdamW steps with learning rate $.002$, weight decay $10^{-4}$, gradient clipping at $1.0$ and batch size 128.

We trace the part of the final state due to the key by multiplying its initial write by all subsequent forget gates. Let $u=(w_0\odot v_0)\odot\prod_{t>0}f_t$. The readout proxy averages $\norm{W\,\mathrm{diag}(\gamma)u/(\widehat\sigma+10^{-5})}_2$ over evaluation examples. Here $W$ denotes the linear readout and $\gamma$ the normalization gain. The one-step horizon estimate $H_\lambda=\log(.05)/\log\lmax$ is in token steps. We divide it by the actual delay $d=L-1$ to compare different lengths.

\begin{figure}[H]
\centering
  \includegraphics[width=0.78\linewidth]{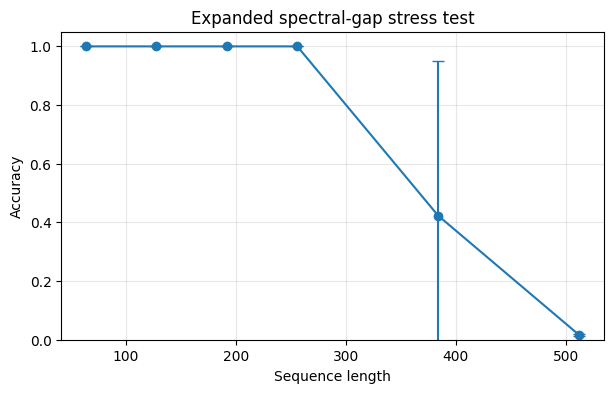}
  \caption{Accuracy against sequence length on delayed recall (mean $\pm$ s.d.\ over five seeds). Accuracy drops after $L=256$.}
\label{fig:expanded_memory_cliff}
\end{figure}

\begin{figure}[H]
\centering
  \includegraphics[width=0.78\linewidth]{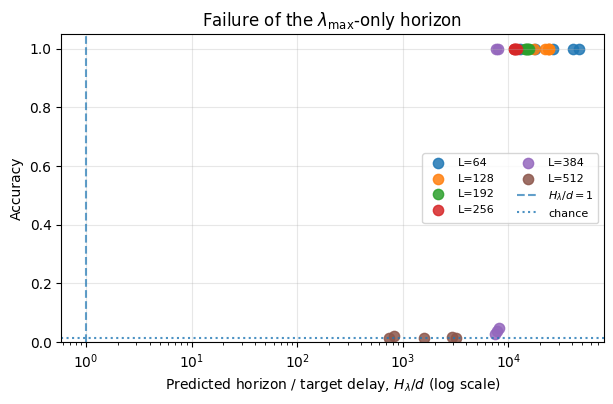}
  \caption{Accuracy against the horizon-to-delay ratio $H_\lambda/d$ (log scale); colors are sequence lengths, the dashed line marks a ratio of one and the dotted line chance. Failed runs also lie far to the right of one.}
\label{fig:lambda_max_failure}
\end{figure}

\begin{figure}[H]
\centering
  \includegraphics[width=0.72\linewidth]{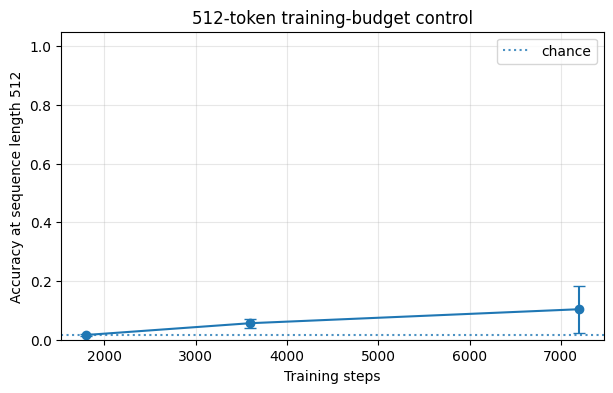}
  \caption{Accuracy at length 512 against training steps (mean $\pm$ s.d.\ over five seeds); the dotted line is chance. Longer training helps only modestly.}
\label{fig:budget_control_512}
\end{figure}

\paragraph{Length and budget results.}
Table~\ref{tab:spectral_gap_stress} and Figure~\ref{fig:expanded_memory_cliff} show how accuracy falls with length. Figure~\ref{fig:lambda_max_failure} compares accuracy with the estimated horizon. We report correlations over 24 runs in Table~\ref{tab:transfer_correlation}. Tables~\ref{tab:baselines} and~\ref{tab:budget_control_512} and Figure~\ref{fig:budget_control_512} compare architectures and training budgets. At $L=512$ the 50.1k-parameter nonselective diagonal model and the 413k-parameter 2-layer Transformer both attain $1.00$ accuracy. Giving the selective model $4\times$ as many training steps raises accuracy from $.016$ to $.104$. At lengths 192 to 384, and in the two longer runs at length 512, $H_\lambda$ sits at the ceiling imposed by clipping, about 2,956,472 steps. There $H_\lambda/d$ reflects only the clip and the delay, which limits what the failure of $\lmax$ shows.

\begin{table}[H]
\centering\footnotesize
\setlength{\tabcolsep}{3pt}
\maxsizebox{\linewidth}{!}{%
\begin{tabular}{lrrrrr}
\toprule
Length & Seeds & Accuracy & Min. & Max. & $H_{\lambda}/d$ \\
\midrule
64  & 5 & $1.000 \pm 0.000$ & 1.000 & 1.000 & $28881.66 \pm 14353.59$ \\
128 & 5 & $1.000 \pm 0.000$ & 1.000 & 1.000 & $22221.16 \pm 2366.10$ \\
192 & 5 & $1.000 \pm 0.000$ & 1.000 & 1.000 & $15478.91 \pm 0.00$ \\
256 & 5 & $1.000 \pm 0.000$ & 1.000 & 1.000 & $11594.01 \pm 0.00$ \\
384 & 5 & $0.423 \pm 0.527$ & 0.029 & 1.000 & $7719.25 \pm 0.00$ \\
512 & 5 & $0.016 \pm 0.003$ & 0.014 & 0.020 & $1878.51 \pm 1163.85$ \\
\bottomrule
\end{tabular}}
\caption{Controlled delayed recall across sequence lengths (chance $=1/64=0.015625$). Rows are lengths; accuracy and $H_\lambda/d$ are means $\pm$ s.d.\ over seeds, with minimum and maximum accuracy. Accuracy falls at $L=384$ and $512$ although $H_\lambda/d$ stays far above one.}
\label{tab:spectral_gap_stress}
\end{table}

\begin{table}[H]
\centering\footnotesize
\setlength{\tabcolsep}{2.5pt}
\maxsizebox{\linewidth}{!}{%
\begin{tabular}{lrrrr}
\toprule
 & \multicolumn{2}{c}{Pearson $r$ with accuracy} & \multicolumn{2}{c}{Range after training} \\
\cmidrule(lr){2-3}\cmidrule(lr){4-5}
Statistic & All 24 runs & $L=384$ only & Solved (11) & Failed (13) \\
\midrule
Key-path proxy & $0.917$ & $0.965$ & $\ge 39.98$ & $\le 0.299$ \\
$\lmean$ & $-0.968$ & $-0.996$ & $0.248$--$0.588$ & $0.870$--$0.913$ \\
$\lmax$ & $0.418$ & undefined & -- & -- \\
$H_\lambda/d$ & $0.793$ & undefined & -- & -- \\
\bottomrule
\end{tabular}}
\caption{Post-training statistics across 24 runs (8 seeds each at $L\in\{256,384,512\}$). Columns give correlations with accuracy and the range of each statistic in solved and failed runs. The key-path proxy separates the two groups without overlap. The mean gate $\lmean$ separates them too, with the opposite sign.}
\label{tab:transfer_correlation}
\end{table}

\begin{table}[H]
\centering\small
\setlength{\tabcolsep}{4pt}
\begin{adjustbox}{max width=\linewidth}
\begin{tabular}{lrrrrr}
\toprule
Model (params) & 64 & 128 & 256 & 384 & 512 \\
\midrule
Selective (66.5k)    & $1.00$ & $1.00$ & $1.00$ & $0.42$ & $0.02$ \\
Nonselective (50.1k) & $1.00$ & $1.00$ & $1.00$ & $1.00$ & $1.00$ \\
Transformer (413k)   & $1.00$ & $1.00$ & $1.00$ & $1.00$ & $1.00$ \\
\bottomrule
\end{tabular}
\end{adjustbox}
\caption{Mean accuracy over five seeds for each model (rows) and sequence length (columns). Only the selective model loses accuracy.}
\label{tab:baselines}
\end{table}

\begin{table}[H]
\centering\footnotesize
\setlength{\tabcolsep}{3pt}
\maxsizebox{\linewidth}{!}{%
\begin{tabular}{lrrrrr}
\toprule
Steps & Seeds & Accuracy & Min. & Max. & $H_\lambda/d$ \\
\midrule
1800 & 5 & $0.016 \pm 0.003$ & 0.014 & 0.020 & $1878.51 \pm 1163.85$ \\
3600 & 5 & $0.056 \pm 0.016$ & 0.030 & 0.070 & $5785.66 \pm 0.00$ \\
7200 & 5 & $0.104 \pm 0.080$ & 0.059 & 0.247 & $5785.66 \pm 0.00$ \\
\bottomrule
\end{tabular}}
\caption{Training-budget control at sequence length $L=512$. Rows are numbers of training steps; columns are as in Table~\ref{tab:spectral_gap_stress}. Four times the steps leaves mean accuracy low.}
\label{tab:budget_control_512}
\end{table}

\begin{figure}[H]
\centering
  \includegraphics[width=0.72\linewidth]{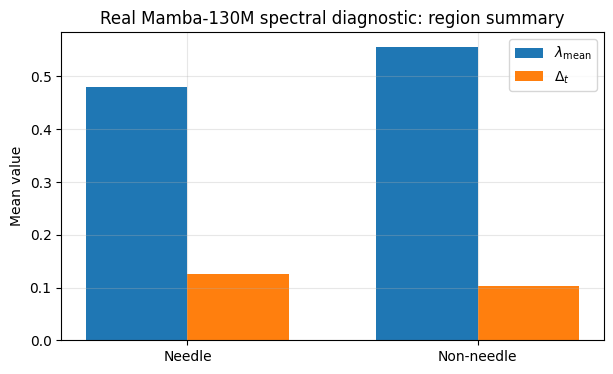}
  \caption{Mean $\lmean$ and timestep $\Delta_t$ inside (Needle) and outside the inserted span for Mamba-130M. The inserted span has the smaller mean transition.}
\label{fig:real_mamba_region_summary}
\end{figure}

\paragraph{Mamba-130M fixed-key probe details.}
We place the key at positions 96, 256 and 416 in each of 10 base texts, for a total of 30 prompts. Each prompt has 512 tokens and ends with ``What is the secret key? The secret key is''. We decode greedily and record an exact match if the first 6 generated tokens contain ``12345''. 
\paragraph{Gradient transfer estimates.}
To estimate unsigned gradient transfer, we use four Rademacher probes $r$ on the query logits, scale each by $1/\sqrt{V}$ for vocabulary size $V$ and average the root mean square norms. Table~\ref{tab:real_mamba_multi_summary} and Figure~\ref{fig:real_mamba_region_summary} compare transitions inside and outside the key. Table~\ref{tab:retrieval_causal} gives the results of masking the key. For the masking run we compute $u_s=(\tfrac14\sum_{k=1}^4\|J_s^\top r_k\|^2)^{1/2}$, average $u_s$ within a span, then average over prompts. This yields 74.46 on the inserted span, 5.22 on the length-matched random span and 4.31 on remaining context. 

\begin{figure}[H]
\centering
  \includegraphics[width=0.72\linewidth]{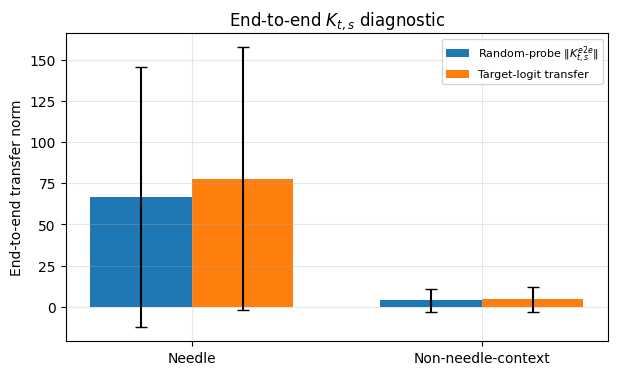}
  \caption{End-to-end gradient transfer by source region, using random probes or the target logit; whiskers show the spread across positions. Mean transfer is larger on the inserted span, with wide spread.}
\label{fig:end_to_end_K_region}
\end{figure}

Table~\ref{tab:end_to_end_K} and Figure~\ref{fig:end_to_end_K_region} report a separate four-probe estimate on 210 inserted and 14,850 noninserted positions and the gradient of one target logit. The first comparison averages matched spans per prompt. The second gives every noninserted position weight and also measures the derivative of the target logit before any random projection. The inserted-span probe means (74.46 and 66.70) are readings from separate probe runs. We therefore use the randomized span comparison for the insertion effect and the pooled figures to describe the regional gradients.

\begin{table}[H]
\centering\footnotesize
\setlength{\tabcolsep}{3pt}
\maxsizebox{\linewidth}{!}{%
\begin{tabular}{lrrr}
\toprule
Statistic & Needle & Non-needle & Diff. \\
\midrule
$n$ (layer--token) & 5{,}040 & 363{,}600 & -- \\
$\lmax$ & $0.999990 \pm 0.000030$ & $0.999997 \pm 0.000024$ & $-0.000007$ \\
$\lmean$ & $0.480427 \pm 0.181399$ & $0.555996 \pm 0.213117$ & $-0.075569$ \\
$\Delta_t$ & $0.126052 \pm 0.122573$ & $0.102032 \pm 0.115313$ & $+0.024020$ \\
$H_{\lmean}$ & $7.446 \pm 16.720$ & $17.592 \pm 44.972$ & $-10.145$ \\
\bottomrule
\end{tabular}}
\caption{Mamba-130M spectral statistics over 30 prompts and 24 layers ($\pm$ s.d.\ across correlated layer--token cells). Columns compare the inserted span (Needle) with the other positions. $\lmax$ is near one in both.}
\label{tab:real_mamba_multi_summary}
\end{table}

\begin{table}[H]
\centering\small
\setlength{\tabcolsep}{3pt}
\maxsizebox{\linewidth}{!}{%
\begin{tabular}{lr}
\toprule
Diagnostic & Value \\
\midrule
Exact-match retrieval (30 prompts) & $0.833$ $[0.664,0.927]$ \\
Early / middle / late & $0.90 / 0.80 / 0.80$ \\
Mean target-logit drop after masking & $0.597$ \\
Matched-span transfer: inserted & $74.46$ \\
\quad length-matched random / context & $5.22$ / $4.31$ \\
Inserted / matched-random ratio & $14.27\times$ \\
\bottomrule
\end{tabular}}
\caption{Retrieval, masking and gradient transfer in Mamba-130M (30 prompts; unclustered Wilson interval). Rows give one diagnostic each. Gradient transfer is much larger on the inserted span than on a matched random span.}
\label{tab:retrieval_causal}
\end{table}

\begin{table}[H]
\centering\small
\setlength{\tabcolsep}{3pt}
\maxsizebox{\linewidth}{!}{%
\begin{tabular}{lrrr}
\toprule
Statistic & Needle & Non-needle & Difference \\
\midrule
$n$ & 210 & 14{,}850 & -- \\
$\norm{K^{\eetwoe}}_{\mathrm{probe}}$ & 66.702 & 3.856 & +62.846 \\
Probe sq. & $1.0691\times10^{4}$ & 65.926 & $+1.0625\times10^4$ \\
Target & 77.705 & 4.512 & +73.194 \\
Target sq. & $1.2390\times10^{4}$ & 79.533 & $+1.2311\times10^4$ \\
\bottomrule
\end{tabular}}
\caption{A separate end-to-end probe, pooled across source positions. Probe summarizes four randomized logit projections; Target uses the key-token logit alone. All noninserted positions serve as the comparator. Rows give position counts, mean norms and mean squared norms. Both readings are far larger on the inserted span.}
\label{tab:end_to_end_K}
\end{table}

\section{Controlled Swaps, LAMBADA, and Grammatical Edit Protocols}
\label{app:swaps}

This appendix gives the controls and protocols behind Sections~\ref{sec:keyswap} and~\ref{sec:exp_natural}.

\paragraph{Threshold and score checks.} Table~\ref{tab:swap-oriented-detail} lists the raw-score AUCs and Brier scores of the oriented fits, and Table~\ref{tab:swap-signed-logistic} the fits on signed features. The sign rule reproduces the recorded tie convention by testing $(g>0)\ne(g-sd>0)$. For binary predictions the AUC is balanced accuracy, $1-\tfrac12(\mathrm{FN}/P+\mathrm{FP}/N)$. With 21 and 26 classification errors and 88 and 90 positive swaps, this gives lower bounds of $.881$ and $.856$. The observed binary contrast AUCs are .897/.873. The bound concerns the sign rule's binary predictions. The signed-feature logistic fit gives its own ranking and threshold predictions. 

\paragraph{Cross-fitting check.} In a separate post-hoc check, we cross-fit in six folds over the 72 held-out names. The AUCs for $|g|$, target and contrast are .687, .841 and .979 at 130M, and .624, .846 and .964 at 370M. Each name stays in one fold. Each fold refits its standardization and logistic model on the other names. These cross-fits use the 216-swap panel for fitting and evaluation in disjoint folds. The main table instead uses the untouched 270-swap fit.

\begin{table}[H]\centering\small
\begin{tabular}{@{}lrrrrr@{}}\toprule
Checkpoint & Raw target $s$-score AUC & Raw contrast $s$-score AUC & \multicolumn{3}{c}{Oriented logistic Brier}\\
 & & & $|g|$ only & Target & Contrast\\\midrule
130M & .848 & .977 & .217 & .173 & .055\\
370M & .853 & .961 & .241 & .157 & .085\\
\bottomrule\end{tabular}
\caption{Probability and score checks on the same 216 swaps per checkpoint. The raw scores use the pilot-derived scale. Smaller Brier scores mean better probabilistic predictions. Rows are checkpoints. The contrast has the higher raw-score AUC and the lower Brier score in both.}\label{tab:swap-oriented-detail}
\end{table}

\begin{table}[H]\centering\footnotesize
\begin{tabular}{lrrr}\toprule
Model & Margin only & Margin + T & Margin + C\\\midrule
130M & .835 / .177 & .836 / .183 & .835 / .178\\
370M & .773 / .217 & .771 / .217 & .771 / .214\\\bottomrule
\end{tabular}
\caption{Signed-feature AUC / Brier on the same 216 swaps as Table~\ref{tab:decision-newflips}. Three standardized logistic models, each fitted on the preceding 270 examples, use the original signed margin alone or with the target (T) or contrast (C) directional derivative. No threshold for binary prediction enters AUC. The earlier 270-example probability comparison additionally used position and length covariates, and the target model used gradient norm. Adding either derivative to the signed margin changes AUC very little.}
\label{tab:swap-signed-logistic}
\end{table}

\paragraph{Two-answer color register (72, 270, and 216 swaps).}
We divide 48 cue identities equally between fitting and evaluation. Each identity appears at positions 1, 3 and 4 in separate prompts, and the colors are distinct single tokens. On the 72 evaluation prompts (Table~\ref{tab:keyswap}), the midpoint estimate of the swap effect has mean absolute errors of .35 and 2.82 logits for 130M and 370M, respectively. The corresponding errors at the initial embedding are 1.03 and 1.43. Thus midpoint evaluation improves the ranking at both sizes but improves absolute error only at 130M. For predicting recall on the intact prompt, adding the contrast feature to logistic regression changes the area under the ROC curve from .718 to .700 at 130M and from .747 to .676 at 370M.

\paragraph{Pilot swaps and feature sets.}
The pilot uses 90 fitting keys and 90 unseen keys, with 3 positions per unseen key and 4 disjoint templates. Without scale tuning, the midpoint estimate gives the correct sign on $263/270$ and $261/270$ cases at the two sizes. Table~\ref{tab:decision-flips} compares the probability forecasts on these swaps, where target and contrast probes nearly tie. That result does not contradict Table~\ref{tab:swap-prob-control}, because the feature sets differ. The 270-swap forecasts also used position and length covariates, and their target model used the gradient norm. On the 216 swaps, Tables~\ref{tab:swap-prob-control} and~\ref{tab:swap-signed-logistic} share panels and differ in whether the features are oriented to the original winner; only the oriented fits separate the two derivatives. The contrast's advantage therefore depends on the setup, and we have no ablation that varies one feature at a time across both panels.

\paragraph{Held-out test.}
For the original-input test we choose a nonnegative scale from $[0,3]$ in steps of $.25$ using only the 270 pilot swaps. We fix this scale before evaluating any of the 216 new swaps. The test uses 72 new names in 3 positions and 4 new templates (Table~\ref{tab:decision-newflips}).

\begin{table}[H]\centering\small
\begin{adjustbox}{max width=\linewidth}
\begin{tabular}{@{}lrr@{}}\toprule
Measurement (72 prompts) & 130M & 370M\\\midrule
Target above competitor / top-1 & 25 / 15 & 39 / 14\\
Swap-effect corr.\ (target) & $-.15$ & $-.05$\\
\quad Initial contrast derivative & $.22$ & $.37$\\
\quad Midpoint contrast derivative & $.91$ & $.77$\\
Recall Brier, base / +contrast & $.202$ / $.202$ & $.194$ / $.218$\\\bottomrule
\end{tabular}
\end{adjustbox}
\caption{Two-answer color register on 72 prompts per checkpoint (columns). Rows give how often the target beats the competitor and is top-1, rank correlations of predicted and observed swap effects, and the Brier score of recall forecasts without and with the contrast (lower is better). Midpoint gradients rank effects far better, but the contrast does not improve recall forecasts.}
\label{tab:keyswap}
\end{table}

\begin{table}[H]\centering\small
\setlength{\tabcolsep}{2.5pt}
\begin{adjustbox}{max width=\linewidth}
\begin{tabular}{llrrrr}
\toprule
Model & Probe & Brier T & Brier C & AUC T & AUC C \\
\midrule
130M & Input & 0.135 & 0.138 & 0.877 & 0.875 \\
130M & Midpoint & 0.139 & 0.135 & 0.877 & 0.878 \\
370M & Input & 0.202 & 0.203 & 0.781 & 0.780 \\
370M & Midpoint & 0.204 & 0.202 & 0.780 & 0.782 \\
\bottomrule
\end{tabular}
\end{adjustbox}
\caption{Target-only (T) vs.\ competitor-aware (C) probes on 270 held-out swaps per checkpoint. Rows give the checkpoint and where the gradient is taken; columns give Brier score (lower is better) and AUC. The two probes are nearly equal here.}
\label{tab:decision-flips}
\end{table}

\begin{table}[H]\centering\small
\setlength{\tabcolsep}{2.5pt}
\begin{adjustbox}{max width=\linewidth}
\begin{tabular}{lrrrrr}
\toprule
Model & Flips & Never & Unit T/C & Fit T/C & Gain (pp) \\
\midrule
130M & 88 & 128 & 151/195 & 147/195 & $[13.0, 31.5]$ \\
370M & 90 & 126 & 167/190 & 167/190 & $[3.2, 18.1]$ \\
\bottomrule
\end{tabular}
\end{adjustbox}
\caption{Correct flip predictions out of 216 using original inputs only. Flips and Never count the outcomes; Unit and Fit give correct counts for target (T) and contrast (C) at unit and pilot-fitted scale; Gain is the simultaneous interval for fitted C minus T in percentage points. Both intervals lie above zero.}
\label{tab:decision-newflips}
\end{table}

\begin{figure}[H]
\centering
  \includegraphics[width=\columnwidth]{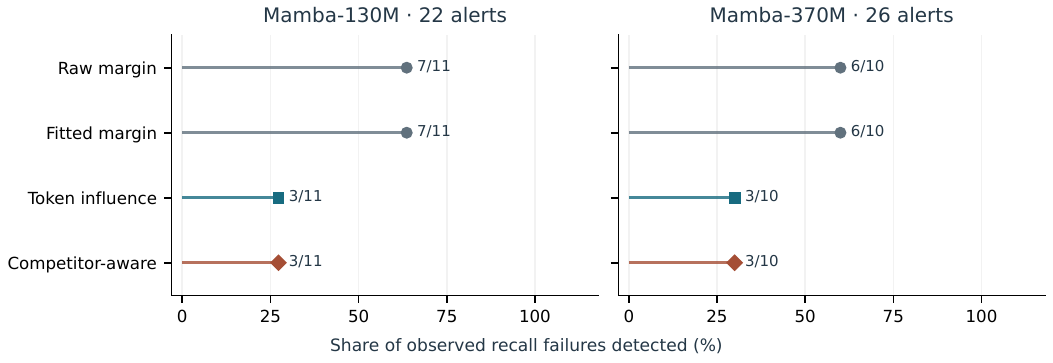}
  \caption{Failures detected on the initial small six-choice distractor-swap panel at a one-fifth alert budget, by rule (rows) and checkpoint (panels). The margin rules find more failures than the gradient probes on this small panel.}
\label{fig:matched-comparison}
\end{figure}

\paragraph{Six-choice distractor swaps.}
The initial study uses 144 development keys and 160 evaluation keys. It yields only 11 failures at 130M and 10 at 370M. At a probability threshold of .5 all three predictors miss every failure. When allowed to flag one fifth of the eligible examples, the raw margin finds $7/11$ and $6/10$, while each gradient probe finds 3 at each size (Table~\ref{tab:matched-alerts} and Figure~\ref{fig:matched-comparison}). The larger prospective audit evaluates 4,608 contexts per checkpoint. It includes 1,536 unseen keys in 3 positions and uses 4 held-out templates. Table~\ref{tab:nested-alerts} in the main text gives the primary comparison and Table~\ref{tab:nested-controls} gives all controls.

\begin{table}[H]\centering\small
\setlength{\tabcolsep}{3pt}
\begin{adjustbox}{max width=\linewidth}
\begin{tabular}{@{}lrrrrrrr@{}}\toprule
Model & Alerts & Fails & Raw & Fit & Infl. & Contr. & Prec.\ CI (pp)\\\midrule
130M & 22 & 11 & 7 & 7 & 3 & 3 & $[-20.0, 13.0]$\\
370M & 26 & 10 & 6 & 6 & 3 & 3 & $[-16.0, 15.4]$\\
\bottomrule\end{tabular}
\end{adjustbox}
\caption{Initial small six-choice panel at equal one-fifth alert counts. Columns give alerts, failures, failures found by the raw margin, fitted margin, token influence and contrast probe, and the precision interval for Contrast minus Influence. Both intervals include zero.}
\label{tab:matched-alerts}
\end{table}

\begin{table}[H]\centering\small
\setlength{\tabcolsep}{3pt}
\begin{adjustbox}{max width=\linewidth}
\begin{tabular}{@{}llrr@{}}\toprule
Model & Rule & Hits & Recall (\%)\\\midrule
130M & raw / fitted margin & 73 / 73 & 70.2 / 70.2\\
130M & aug. / cov. / full & 72 / 68 / 77 & 69.2 / 65.4 / 74.0\\
130M & contrast / influence & 39 / 34 & 37.5 / 32.7\\
370M & raw / fitted margin & 82 / 82 & 65.1 / 65.1\\
370M & aug. / cov. / full & 77 / 61 / 65 & 61.1 / 48.4 / 51.6\\
370M & contrast / influence & 64 / 61 & 50.8 / 48.4\\
\bottomrule\end{tabular}
\end{adjustbox}
\caption{Fixed predictors on the large prospective six-choice panel. Aug. adds the directional derivative to the margin. Cov.\ is the covariate set (winner margin, replacement margin, entropy and replacement-is-rival indicator), and Full adds the gradient norm and derivative to it. Hits and recall are per checkpoint; Table~\ref{tab:nested-alerts} gives the primary comparison. No added feature set finds more failures than the raw margin at both checkpoints.}
\label{tab:nested-controls}
\end{table}

Table~\ref{tab:raw-lambada} gives the single-feature LAMBADA controls.

\begin{table}[H]\centering\small
\begin{tabular}{lrrrr}\toprule
Model & Uniform & Raw margin & Target & Contrast\\\midrule
Mamba-1 130M & 26.2 & 38 & 38 & 37\\
Mamba-1 370M & 24.2 & 37 & 34 & 31\\
Mamba-2 1.3B & 22.4 & 32 & 33 & 36\\
Pythia 1.4B & 23.9 & 34 & 33 & 35\\\bottomrule
\end{tabular}
\caption{One-feature, post-hoc LAMBADA controls. Uniform gives the exact expected count $kF/N$ for $F$ flips among $N$ eligible passages; the other columns rank ascending by the original margin or the signed derivative along the edit. Scores tied at the cutoff use passage ID. Budgets are 49, 49, 49 and 50. Raw margin exceeds Uniform on every model, and neither derivative consistently improves on it.}
\label{tab:raw-lambada}
\end{table}
\paragraph{LAMBADA and grammatical-edit protocols.}
For LAMBADA \citep{paperno-etal-2016-lambada} we use a fixed lexical exclusion list. Each passage must supply a distinct alphabetic target word outside the stopword list and at least three distinct eligible foil tokens. We take the final 97 tokens at most, including the target, so that the model sees no more than 96 context tokens. We fit the five forecasting rules on 128 distinct target words and fix them before scoring the 256 held-out passages. Each checkpoint uses the same source position, replacement and four vocabulary IDs for a given passage.

The decay rule accumulates the token-dependent transitions between source and query. In the middle layer we take the largest log survival and the mean survival over modes. In Mamba-2 we aggregate the corresponding scalar decays over heads. We omit this rule for the Transformer, which has no selective transition. Both gradient rules use the difference between the replacement and source embeddings as the perturbation direction. One differentiates the target logit alone. The other differentiates its difference from the strongest competing logit. For Mamba-2 and Pythia we resample the initially correct passages 6,000 times and rerank them within each draw. We use two-sided bootstrap percentiles with a Bonferroni correction for five comparisons.

Table~\ref{tab:grammaredits} reports two grammatical interventions. The remote edit reorders BLiMP material \citep{warstadt-etal-2020-blimp-benchmark} from 6 paradigms. We use 256 development prefixes and 1,280 held-out prefixes. Per 32 items the median forward pass takes .29 and .53 seconds at 130M and 370M, respectively. Computing all features takes 2.00 and 4.94 seconds. Both this panel and the local one below fall short of the prespecified 20-flip threshold.

For local subject--verb attraction \citep{marvin-linzen-2018-targeted} we evaluate all 1,560 equal-length lexical frames from 190 lemma pairs. The norm control finds 8 and 1 flips at the two sizes. Gradient$\times$input saliency finds 7 and 1. For 64 items the original forward pass takes a median of .147 and .300 seconds. A fresh forward and backward pass takes .794 and 1.956 seconds, and scoring the altered text takes .151 and .314 seconds.

\begin{table}[H]\centering\small\setlength{\tabcolsep}{2.7pt}
\begin{adjustbox}{max width=\linewidth}
\begin{tabular}{@{}llrrrrr@{}}\toprule
Edit & Model & Correct & Flips & Alerts & Gap & Probe\\\midrule
Remote & 130M & 1{,}255 & 6 & 251 & 6 & 2\\
Remote & 370M & 1{,}257 & 4 & 251 & 4 & 4\\
Local & 130M & 1{,}560 & 18 & 312 & 13 & 9\\
Local & 370M & 1{,}560 & 3 & 312 & 2 & 3\\
\bottomrule\end{tabular}
\end{adjustbox}
\caption{Grammatical edits at a one-fifth alert budget (Gap = raw original logit margin; Probe = registered gradient forecast). Rows give edit and checkpoint, with originally correct prompts, flips among them, alerts and flips found by each rule. All flip counts are small, at most 18.}
\label{tab:grammaredits}
\end{table}

\section{Audit panels and decision rules}\label{app:audit-map}
This appendix sets out which models, budget and decision rule support each comparison, and which panels are post-hoc or reuse earlier targets (Table~\ref{tab:audit-map}). The query-order study and OLMo-2 are described in Appendix~\ref{app:arc-queue}.
\begin{table*}[t]\centering\footnotesize
\begin{tabularx}{\textwidth}{@{}p{.19\textwidth}p{.19\textwidth}p{.22\textwidth}X@{}}\toprule
Panel & Models & Budget or decision & Interpretation\\\midrule
Color registers, 72 / 270 / 216 & Mamba-1 130M, 370M & Effect ranking / probability / binary sign & Successive panels. Scale selected on 270, then frozen on 216. New AUC/Brier controls are retrospective.\\
Six-choice, 4,608 & Mamba-1 130M, 370M & One fifth of correct originals & Expanded prospective set after low-event pilot. Shared alert budget per checkpoint.\\
LAMBADA, 256 & Four small checkpoints & One fifth of correct originals & Fixed source edits. Single-feature and uniform baselines were added post hoc.\\
Grammar, 1,560 local frames & Mamba-1 130M, 370M & Fixed alert budget & Low event counts on both local and remote controls.\\
ComQA, 200 & Four small checkpoints & 40 alerts, then time only (L40S) & Reusing targets for a subsequent deadline experiment conditions inference on the same panel.\\
ComQA, 240 & Mamba-1 130M / Qwen 7B & Three search rotations (A10G/L40S) & Fresh target and foil pool. Qwen yields seven affected targets. Four-arm equal-schedule follow-up is post-hoc.\\
Third-wording ComQA & Qwen2.5 7B / Mistral 7B & Four forward-only rotations (L40S) & Harder request wording selected without seeing outcomes.\\
ARC, 400 & Pythia / Qwen 7B / Mistral 7B & Four rotations (BF16 L40S); separate FP32 repeat & Both precisions share questions. Qwen FP32 misses the development enrollment threshold.\\
\bottomrule\end{tabularx}
\caption{Which records, budgets and devices support each comparison. Rows are panels, with the number of queries or prompts where given. Columns give the models, the budget or decision scored, and how to read the result. Each model has its own time allowance. The controlled-register panels change the queried fact, whereas the ComQA and choice-order interventions preserve the annotated answer. Compare results within a panel and model, not across rows.}\label{tab:audit-map}
\end{table*}

\subsection{Earlier time-only ComQA audit}
Our first deadline comparison on ComQA had no unranked control, so it does not isolate what a learned edit order contributes.

\begin{figure}[!htb]
\centering
  \includegraphics[width=.55\textwidth]{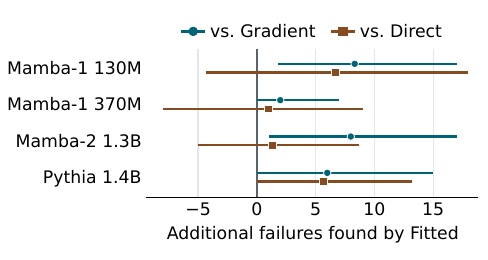}
  \caption{Paired difference in confirmed failures at the common deadline, in queries, for each checkpoint (rows). Circles compare Fitted with Gradient and squares compare Fitted with Direct. Positive values favor Fitted. Bars are intervals with the same directional adjustment across four checkpoints as Table~\ref{tab:time-only}. Every interval against Direct includes zero.}
\label{fig:clock-pairs}
\end{figure}

\paragraph{Pilot search with a fixed edit bank.}
We first measured Direct, Fitted and Gradient on the same 200 queries at each checkpoint. All three charge the same original scoring, and the two rankers can revisit unresolved queries. On every checkpoint, the interval for the paired difference between Fitted and Direct includes zero (Table~\ref{tab:time-only}). The differences favor Fitted over Gradient at Mamba-1 130M and Mamba-2 1.3B. This comparison changes both the edit order and the search schedule, so we need the unranked schedule before we can say what a learned ranking contributes. Figure~\ref{fig:clock-pairs} gives both sets of paired intervals.

\begin{table}[H]\centering\small
\setlength{\tabcolsep}{3.7pt}
\begin{adjustbox}{max width=\linewidth}
\begin{tabular}{@{}lrrrrrrrl@{}}\toprule
 & \multicolumn{2}{c}{Exhaustive check} & & \multicolumn{3}{c}{Confirmed by deadline} &
 \multicolumn{2}{c}{Fitted minus Gradient}\\
\cmidrule(lr){2-3}\cmidrule(lr){5-7}\cmidrule(l){8-9}
Model & Correct & Affected & Clock (s) & Direct & Fitted & Gradient & Gain & Adj.\ interval\\\midrule
Mamba-1 130M & 128 & 41 & 10.37 & 27.3 & 34.0 & 25.7 & 8.3 & $[1.8,17.0]$\\
Mamba-1 370M & 170 & 41 & 26.55 & 32.0 & 33.0 & 31.0 & 2.0 & $[0.0,7.0]$\\
Mamba-2 1.3B & 190 & 24 & 80.59 & 20.7 & 22.0 & 14.0 & 8.0 & $[1.0,17.0]$\\
Pythia 1.4B & 179 & 26 & 61.62 & 20.3 & 26.0 & 20.0 & 6.0 & $[0.0,15.0]$\\
\bottomrule\end{tabular}
\end{adjustbox}
\caption{Time-only ComQA audit on 200 query clusters. Rows are checkpoints. Correct and Affected count queries in the exhaustive check, and Clock is the deadline in seconds. An affected query has a correct original answer and a wrong answer on at least one of 15 edits. Fitted uses the four forward features. Confirmed counts are queries, averaged over three timing rotations and including revisits. Gain and interval are paired differences, Fitted minus Gradient, in confirmed queries, adjusted jointly across six directed comparisons at each of four checkpoints. The table omits the comparison with Direct, whose intervals all include zero (Figure~\ref{fig:clock-pairs}).}\label{tab:time-only}
\end{table}

\section{ComQA Live Workflow, Power Pilots, and Validation Scope}
\label{app:faq-forecast}\label{app:future}
This appendix records how the ComQA and ARC-Challenge audits were built and run, and which pilot panels had too few changes to take further.

\paragraph{ComQA construction, alignment, and kernels.}
We merge the ComQA training and development files \citep{abujabal-etal-2019-comqa} and keep human-annotated paraphrase clusters with a single agreed answer. We exclude unclustered rows and collisions between normalized questions. A fixed hash assigns whole clusters to four disjoint sets. We use 100 for development, 8 for timing, 200 for the forward-only comparison and 200 for the live audit.

We score each of the four complete answers by its mean conditional log probability per token. For paraphrases of unequal length, Gradient aligns shared tokens and resamples embeddings within the replaced intervals. It sums the contributions of the individual records. We evaluate every edit selected for confirmation on the exact replacement text.

On the development queries we measure the cost of scanning all 15 edits, computing the gradient and confirming a single edit. With the sequential Transformers implementation resident in FP32, the median times for these operations are 300, 1812 and 230 ms at 130M and 820, 7134 and 449 ms at 370M. No query meets the timing criterion ($0/56$ and $0/86$). The released fused CUDA kernels for selective scan and causal convolution reduce these medians to 66, 34 and 13 ms at 130M and 201, 68 and 26 ms at 370M on an L40S in FP32. Comparing winners with the reference gives $0/100$ disagreements on original prompts and $0/1{,}500$ on edited prompts. Scoring prompts singly and in batches gives 0 disagreements.

\paragraph{Time-only protocol and implementation.}
The time-only protocol removes the alert cap, so a method can try another edit on a query it has already visited. Table~\ref{tab:one-pass} restricts each method to a single visit. Table~\ref{tab:uncapped-times} gives the elapsed times and yields when revisits are allowed.
We retain the same clusters, constituent records, answers and role assignments on all four checkpoints. We use the Hugging Face conversion of the state-spaces 1.3B Mamba-2 checkpoint and the public Pythia-1.4B checkpoint. Both use FP32 for the backbone and output head. We rank answers by mean log probability per token. We check the vocabulary entries used in the study across tokenizers and verify the scoring code against the public language-model forward pass.

Eight timing clusters determine the batch size for Direct. The deadline includes the cost of scoring the original prompts and $100$ times the median development time for a 15-edit scan of one query. For Mamba-1 we retain the search allowances chosen in the pilot. In a single pass the search ends at the deadline or when the list ends, whichever comes first. In the continued search the rankers revisit the unresolved queries until the deadline or until they exhaust the edits. After each single-pass run we separately evaluate all 15 edits of every query. These independent winners allow us to check the answers returned by both search schedules.

For each query and workflow we average three indicators of confirmation by the deadline. We resample the 200 query clusters with replacement 6,000 times, keeping all methods and timing rotations together within each query. Six directed contrasts per checkpoint give 24 over the four checkpoints. For each contrast we take the lower quantile at $.05/24$ and obtain the upper endpoint by reversing the contrast. The intervals condition on the shared distractors and observed visit schedules. The three timing rotations use the same queries.

We added the continued search after observing that the 130M model finished the first pass before the deadline. We reran both protocols with identical development fits, first choices, confirmation criteria and time allowances. In the continued search each ranker orders a query's 15 edits before confirmation. Gradient recomputes its ordering on the clock on the first visit and can reuse it thereafter. The two protocols are post-hoc comparisons on the same 200 clusters as the original 40-alert audit.

The two Mamba-1 reruns reproduce the original 400 winners, the first choices of both rankers and all 6,000 edited winners. Across eight timed runs, we find 0 disagreements with the independent scans in 52,789 edit decisions, including those returned after the deadline. Refitting the 19 LAMBADA forecasters on their development records reproduces every held-out alert set. The inauguration example in Sections~\ref{sec:intro} and~\ref{sec:exp_comqa} comes from ComQA cluster 403. Only the second record changes.

\paragraph{First-edit selection at equal opportunity.}
We give each frozen ranker one choice among the same 15 edits on every query. We then look up the winner for that edit in the exhaustive scan. This post-hoc comparison isolates the choice of edit because both rankers reach all 200 queries, whereas the deadline in Table~\ref{tab:one-pass} can interrupt a pass. On Pythia the first edits chosen by the two rankers find 16 failures in common. Fitted alone finds six more and Gradient alone finds one more. The adjusted interval for their five-query difference includes zero.

We filter the rankings by edit length and repeat the comparison without refitting. Of the 3,000 edits, 415 preserve the total token count of the prompt, covering 176 queries. Two length changes in different spans can cancel in this comparison. We therefore also require equal token counts within each changed block of the alignment. This leaves 129 edits on 89 queries with no inserted or deleted blocks. The sets differ in which failures can be detected. Their comparison cannot identify a causal effect of alignment error.

\begin{table}[H]\centering\small
\setlength{\tabcolsep}{5pt}
\begin{adjustbox}{max width=\linewidth}
\begin{tabular}{@{}lrrr@{\qquad}rrr@{\qquad}rrr@{}}\toprule
&\multicolumn{3}{c}{All edits} &\multicolumn{3}{c}{Equal total length}&\multicolumn{3}{c}{Equal changed spans}\\
\cmidrule(lr){2-4}\cmidrule(lr){5-7}\cmidrule(l){8-10}
Model & Aff. & Fit. & Grad. & Aff. & Fit. & Grad. & Aff. & Fit. & Grad.\\\midrule
Mamba-1 130M &41&32&30&20&18&17&5&5&5\\
Mamba-1 370M &41&31&31&23&21&20&4&4&4\\
Mamba-2 1.3B &24&16&14&13&10&11&2&1&1\\
Pythia 1.4B &26&22&17&10&9&8&4&4&4\\\bottomrule
\end{tabular}
\end{adjustbox}
\caption{First-choice edit selection without a deadline. Rows are checkpoints and column groups are edit subsets. Aff. counts initially correct queries for which at least one edit in that subset changes the answer. Fit. and Grad. count how many are found by each ranker's first admissible edit, in queries. Each query contributes once. The equal-span subset leaves very few affected queries.}\label{tab:first-edit}
\end{table}

\begin{table}[H]
\centering\small
\begin{adjustbox}{max width=\linewidth}
\begin{tabular}{@{}lrrrrrrr@{}}
\toprule
 & & \multicolumn{3}{c}{Failures confirmed} & \multicolumn{3}{c}{Elapsed time (s)}\\
\cmidrule(lr){3-5}\cmidrule(lr){6-8}
Model & Clock (s) & Direct & Fitted & Gradient & Direct & Fitted & Gradient\\
\midrule
Mamba-1 130M & 10.19 & 27.7 & 32.0 & 26.7 & 10.25 & 6.24 & 10.21 \\
Mamba-1 370M & 26.11 & 30.0 & 31.0 & 31.0 & 26.21 & 10.96 & 24.15 \\
Mamba-2 1.3B & 76.27 & 20.0 & 16.0 & 14.0 & 76.51 & 28.60 & 76.44 \\
Pythia 1.4B & 61.56 & 20.7 & 22.0 & 17.0 & 61.85 & 17.35 & 33.84 \\
\bottomrule
\end{tabular}
\end{adjustbox}
\caption{Time-only ComQA runs with one visit per query and without the original 40-alert cutoff. Rows are checkpoints. Columns give the time limit, the failures confirmed (queries) and the elapsed time, both times in seconds. Fitted uses four forward features. Fitted and Gradient each try one edit on a visited query and finish early if they reach the end of the list. Table~\ref{tab:time-only} allows further edits on subsequent visits to unresolved queries. Fitted ends well before the limit at every checkpoint.}
\label{tab:one-pass}
\end{table}

\begin{table}[H]
\centering\small
\setlength{\tabcolsep}{4pt}
\begin{adjustbox}{max width=\linewidth}
\begin{tabular}{@{}lrrrrrrrr@{}}
\toprule
 & \multicolumn{2}{c}{Time budget (s)} & \multicolumn{3}{c}{Elapsed time (s)} & \multicolumn{3}{c}{Failures per common minute}\\
Model & Original & Search & Direct & Fitted & Grad. & Direct & Fitted & Grad.\\
\midrule
Mamba-1 130M & 3.78 & 6.58 & 10.42 & 10.37 & 10.39 & 158.2 & 196.8 & 148.5 \\
Mamba-1 370M & 6.43 & 20.12 & 26.65 & 26.57 & 26.57 & 72.3 & 74.6 & 70.1 \\
Mamba-2 1.3B & 19.28 & 61.31 & 81.08 & 80.62 & 80.83 & 15.4 & 16.4 & 10.4 \\
Pythia 1.4B & 8.76 & 52.86 & 61.95 & 61.64 & 61.65 & 19.8 & 25.3 & 19.5 \\
\bottomrule
\end{tabular}
\end{adjustbox}
\caption{Time-only ComQA runs with revisits. Rows are checkpoints. Columns give the time budget for original scoring and for search (s), the elapsed time per workflow (s), and confirmed failures per minute of the common budget. Fitted uses four forward features. Elapsed time includes shared original scoring and the last attempted query. Only answers returned by the deadline count as confirmations. Per-minute yields use the full allocated clock, including unused time when a workflow finishes the list. Across all passes Fitted executed a mean of 485.3, 750.7, 894.7 and 1,168.0 edits per rotation in model order. With revisits, the three workflows use nearly equal elapsed time.}
\label{tab:uncapped-times}
\end{table}

\begin{table*}[t]\centering\small
\setlength{\tabcolsep}{3.0pt}
\begin{adjustbox}{max width=\linewidth}
\begin{tabular}{@{}lrrr@{\quad}rrrr@{\quad}ll@{}}\toprule
& \multicolumn{2}{c}{Exhaustive} && \multicolumn{4}{c}{Confirmed by deadline} & \multicolumn{2}{c}{Fitted difference}\\
\cmidrule(lr){2-3}\cmidrule(lr){5-8}\cmidrule(l){9-10}
Model & Correct & Affected & Clock (s) & Direct & RR & Fitted & Grad. & Over Direct & Over Grad.\\
\midrule\multicolumn{10}{@{}l}{\emph{ComQA, 240 fresh paraphrase clusters}}\\
Mamba-1 130M & 144 & 54 & 20.71 & 36 & \textemdash & 50 & 41 & $[4,25]$ & $[2,17]$\\
Qwen2.5-7B-Instruct & 239 & 7 & 97.95 & 4 & \textemdash & 3 & 2 & $[-6,3]$ & $[0,4]$\\
\midrule\multicolumn{10}{@{}l}{\emph{ARC-Challenge, 400 choice-order questions, BF16 (primary)}}\\
Pythia-1.4B & 89 & 89 & 6.37 & 13 & 17 & 19 & 12 & $[1,13]$ & $[1,14]$\\
Qwen2.5-7B-Instruct & 341 & 49 & 29.77 & 35.5 & 32 & 31 & 11 & $[-13.5,4]$ & $[10,31]$\\
\midrule\multicolumn{10}{@{}l}{\emph{ARC-Challenge, 400 choice-order questions, FP32 (post-hoc repeat)}}\\
Pythia-1.4B & 92 & 92 & 33.24 & 50 & 92 & 92 & 54 & $[28,57.51]$ & $[24.5,52.5]$\\
Qwen2.5-7B-Instruct & 340 & 45 & 178.99 & 41 & 36 & 35.25 & 26 & $[-13.5,0.25]$ & $[2.75,17.5]$\\
\bottomrule\end{tabular}
\end{adjustbox}
\caption{Time-limited audits on fresh ComQA and ARC-Challenge. Rows are checkpoints, grouped by panel. Correct and Affected count questions or query clusters, Clock is in seconds, and the last two columns are paired adjusted 95\% intervals in confirmed failures. An affected question has a correct original answer and at least one edit that changes the predicted answer. Counts average three rotations on ComQA and four on ARC. The clock includes original scoring. Fitted uses four forward features on ComQA and five on ARC. The original ComQA study lacked the round-robin edit control, which the four-rotation comparison in Table~\ref{tab:rr-control} adds. Paired intervals are adjusted over four contrasts within each study. Both ARC protocols use the same questions. Fresh ComQA used an A10G for Mamba and an L40S for Qwen. Fractional bootstrap endpoints use linear quantile interpolation. Neither difference isolates edit order. That needs Fitted $-$ RR, which Tables~\ref{tab:comqa-grad-contrasts} and~\ref{tab:arc-all-contrasts} give.}\label{tab:fresh-comqa}
\end{table*}

\subsection{Independent ComQA panel}\label{app:fresh-comqa}
This subsection sets out how the fresh ComQA panel was kept apart from earlier panels and how its timed answers were checked. Table~\ref{tab:fresh-comqa} gives its time-limited counts.

We exclude the 831 identifiers used for targets or distractors in earlier ComQA fits, timing sets, test panels and their reserves. A salted hash orders the remaining 386 eligible clusters before scoring. We take the first 240 as targets. From the other 146 we select distractors by answer type and lexical overlap, requiring four distinct answers in each context. The resulting contexts use 124 distinct distractor clusters. We retain the original 100 development queries and eight timing queries to fit the rankings and select the time allowances. For each checkpoint we give the search half the extrapolated median development time for scanning all 240 targets. We add the shared cost of scoring and sorting the original queries to each workflow's clock.

Mamba uses its original four-record prefix and the fused FP32 implementation on an NVIDIA A10G. Qwen uses its native single-turn chat template in BF16 on an NVIDIA L40S. We present the same four records in the user prompt and request only the answer. For Qwen the score of each alternative begins at the assistant response boundary. Both checkpoints rank continuations by mean token log probability.

We stopped the first Qwen timing run when recomputing a gradient altered the edit order. We repeated all Qwen workflows with deterministic math attention and a fixed cuBLAS workspace. Every gradient ranking computed on the first visit then matched the previously fixed order. Each checkpoint has its own measured deadline. We compare every timed answer, including late returns, with an independent scan of all 15 edited contexts.

On Mamba-1 130M all 10,052 comparisons agree. On Qwen the 15 disagreements in 11,239 comparisons occur on two of the seven affected targets in the exhaustive scan. Excluding these two leaves 2.0 confirmations for Direct, 2.0 for Fitted and 1.0 for Gradient. We report the answers actually returned by the timed workflows.

We average the three confirmation indicators for each target and method, then resample the 240 targets jointly across methods 10,000 times. The .00625 and .99375 quantiles account for the four primary contrasts. The intervals condition on the fitted search order and the observed timed returns.

\paragraph{Length-matched paraphrases.}
Without consulting model scores we choose human paraphrases that favor equal token counts in each changed span under both tokenizers. We recheck the alignments in the complete prompts separately for each checkpoint. We keep an edit only when every changed span replaces as many tokens as it removes. Each ranker takes its first eligible edit on each query.

On Mamba-1 130M, 131 queries admit a matched edit and 10 can lose a correct answer. Fitted finds 9 and Gradient finds 8. On Qwen2.5-7B-Instruct, 134 queries admit a matched edit but 0 can lose a correct answer. Both rankers find 0. The counts condition on the availability of matched paraphrases. The underlying results also include the corresponding first-choice comparison on the ordinary edit pool.

In a separate check we decode greedily for up to 24 new tokens on the original prompt and on each ranker's first edit. We normalize Unicode, case, punctuation and whitespace before comparing a response with the annotated string. This literal test can reject synonymous answers. We exclude these generations from fitting and timing.

\begin{figure}[H]
\centering
  \includegraphics[width=.92\textwidth]{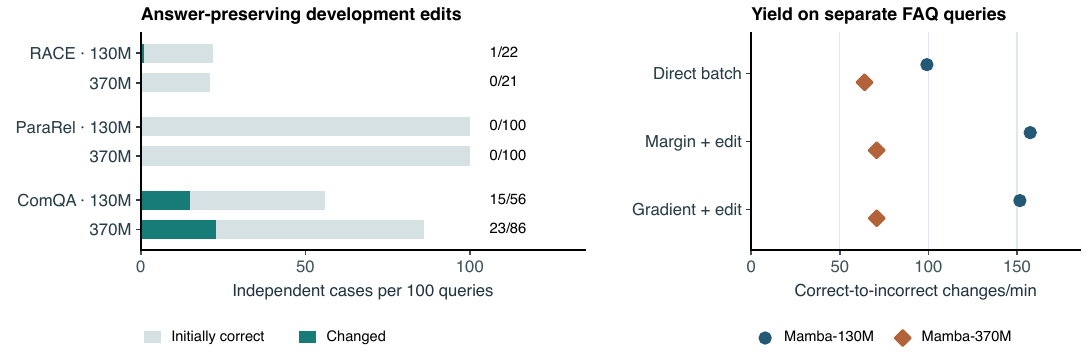}
  \caption{Original 40-alert audit. Left: answer-preserving development edits on RACE, ParaRel and ComQA at both Mamba-1 sizes, in cases per 100 queries (pale bars = initially correct, dark bars = changed; counts at right). Right: confirmed failures per common-budget minute on 200 held-out ComQA queries, on fused CUDA kernels, for Direct, Fitted and Gradient (labeled Direct batch, Margin + edit and Gradient + edit in the figure). Each query contributes at most one confirmation. Of the three development sources, only ComQA has more than one changed case.}
\label{fig:natural-edit-enrollment}
\end{figure}

\paragraph{Original 40-alert and forward-only panels.}
In the original audit each method could raise at most 40 alerts. Figure~\ref{fig:natural-edit-enrollment} reports the number of distinct failures confirmed per minute on the 200 held-out queries. Table~\ref{tab:comqa_live} gives the counts.

We use three workflow-order rotations on the original 200 queries. The six directed comparisons at each of two checkpoints use one-sided paired cluster bootstrap bounds at $.05/12$. We report differences in confirmations per minute of the common time budget. At 130M the adjusted lower bounds for Direct minus Gradient and Direct minus Fitted are $-116.7$ and $-122.5$. The corresponding bounds for Fitted minus Direct and Fitted minus Gradient are $-5.8$ and $-23.3$. For Gradient minus Direct and Gradient minus Fitted they are $-11.7$ and $-35.0$. At 370M the six bounds in the same order are $-27.4$, $-27.4$, $-13.7$, $+0.0$, $-13.7$ and $+0.0$.

On a separate panel of 200 queries we compare three orders using only forward evaluations. At least one paraphrase changes a correct answer on 38 queries at 130M and 46 at 370M. At 130M, Fitted, Direct and blind ordering confirm 22, 18 and 23 changes, respectively (20.7, 20.8 and 21.6 per minute). At 370M they confirm 35, 23 and 35 (17.2, 11.9 and 16.3 per minute). We find 0 disagreements between individual and batched scoring.

\begin{table}[H]
\centering\small
\setlength{\tabcolsep}{4.5pt}
\begin{adjustbox}{max width=\linewidth}
\begin{tabular}{@{}llrrrrr@{}}
\toprule
Model & Workflow & Confirmed & Elapsed (s) & Yield / common min & Yield / charged min & Unique vs.\ alt. \\
\midrule
130M & Direct scan (15 edits) & 17 & 7.08 & 99.2 & 144.0 & 4 (vs.\ both) \\
(128 corr., & Fitted (four features) & 27 & 5.60 & 157.5 & 289.5 & 2 (vs.\ Grad.) \\
41 affected) & Gradient & 26 & 10.30 & 151.7 & 151.4 & 1 (vs.\ Fitted) \\
\midrule
370M & Direct scan (15 edits) & 28 & 22.17 & 64.0 & 75.8 & 5 (vs.\ both) \\
(170 corr., & Fitted (four features) & 31 & 11.16 & 70.8 & 166.6 & 0 (vs.\ Grad.) \\
41 affected) & Gradient & 31 & 24.65 & 70.8 & 75.5 & 0 (vs.\ Fitted) \\
\bottomrule
\end{tabular}
\end{adjustbox}
\caption{Original 40-alert ComQA audit on 200 held-out queries per checkpoint. Rows are workflows within each checkpoint, with its counts of correct and affected queries. Columns give confirmed failures, elapsed seconds, failures per minute of the common budget and of charged time, and confirmations unique against the named alternative. Common-budget horizon is $10.28$\,s (130M) and $26.27$\,s (370M) including shared original scoring ($3.70$\,s and $6.15$\,s), capped at 40 alerts. Runs use fused CUDA kernels and 3 clock rotations, with 0 discrepancies with exhaustive execution. Fitted matches or exceeds Gradient's confirmations in roughly half the elapsed time.}
\label{tab:comqa_live}
\end{table}

\paragraph{Low-event-rate eligibility pilots.}
Before timing the full workflows we require at least 10--20 flips, depending on the pilot, and a gradient cost within the search allowance. None of the three answer-preserving pilots in Table~\ref{tab:pilot_power} meets both conditions. On CommonsenseQA \citep{talmor-etal-2019-commonsenseqa} we exchange two wrong options. For 32 items at 370M the median time is 1.13 seconds for the margin and 28.7 seconds for all features. On RACE-High \citep{lai-etal-2017-race} we permute three distractors. The median sequential gradient times of 6.63 and 16.91 seconds exceed the three-forward allowances of 1.58 and 3.07 seconds at the two sizes. This cost criterion fails on $100/100$ articles. On ParaRel \citep{elazar-etal-2021-measuring} we paraphrase explicit factual statements and observe $0/100$ flips at both sizes.

\begin{table}[H]\centering\small
\setlength{\tabcolsep}{3.5pt}
\begin{adjustbox}{max width=\linewidth}
\begin{tabular}{@{}lrrrr@{}}\toprule
Pilot (items) & Size & Correct & Flips & Gate\\\midrule
CSQA (640) & 130M & 130 & 1 & $<20$ flip gate\\
CSQA (640) & 370M & 121 & 9 & $<20$ flip gate\\
RACE (100) & 130M & 22 & 1 & low events\\
RACE (100) & 370M & 21 & 0 & low events\\
ParaRel (100) & 130M & 100 & 0 & zero flips\\
ParaRel (100) & 370M & 100 & 0 & zero flips\\
\bottomrule\end{tabular}
\end{adjustbox}
\caption{Enrollment power checks on low-flip benchmarks. Rows are pilot and Mamba-1 size. Columns count the originally correct items and the flips among the pilot items, and give the reason each pilot stopped at this gate. No pilot reached ten flips.}
\label{tab:pilot_power}
\end{table}

\subsection{Choice-order audit on ARC-Challenge}\label{app:arc-order}
This subsection specifies the ARC-Challenge audit and shows how its results depend on batch shape and numerical precision.

We use the official ARC-Challenge training and test splits \citep{clark2018arc}. We require four distinct answer texts and exclude repeated question stems and choices that refer to positions, such as \emph{both A and B}. A fixed hash order assigns ten training questions to timing, 160 other training questions to development and 400 test questions to evaluation. A second hash selects 15 distinct permutations per question, excluding the original order. The correct answer text stays fixed. The supplement records the selection code, model and dataset revisions, ordered choices and edited winners.

We prompt Qwen with its single-turn chat template and Pythia with a completion ending in an answer cue. Both models score the four next tokens corresponding to A through D, with a leading space for Pythia. We use an FP32 output projection from the BF16 model.

We fit two logistic regressions with standardized features to answer changes on development questions. Both use the original margin, token-sequence dissimilarity, fraction of choices moved, displacement of the original winner and its margin in the new order if all letter logits stayed fixed. Gradient also estimates how the edit changes this last margin. Three backward passes give the derivatives of three independent differences between letter logits. We project the embedding changes onto these derivatives and map the resulting scores back to the original choices. For unequal lengths we resample by the nearest position in each changed span. All confirmations use the actual edited prompt. The common query order ranks each question by its highest estimated risk over the 15 edits and breaks ties by source ID.

On the same ten timing questions we choose the forward batch size with the smallest median time to scan all permutations, considering 8, 16, 32 and 64. The search allowance is half the selected median per question multiplied by 400. Each workflow pays the same cost for original scoring and the shared ranking. Loading and tokenization are common preprocessing.

Direct takes consecutive edits in batches and exhausts each question's list before proceeding to the next. Round robin takes one edit from each live question in turn and follows the hash order within a question. Fitted and Gradient use the same schedule with their fitted edit rankings. Gradient computes the derivative on its first visit and reuses it. When a batched answer changes, the workflow pays for a second check on the individual prompt. A confirmed change retires the question regardless of correctness. We count a detection only when the original answer was correct and confirmation returned by the deadline. Each workflow occupies each of four run positions once. We also scan all 6,000 edits per model individually.

The two planned contrasts per checkpoint compare the fitted ranker with Direct and with Gradient. In FP32 the independent development scan gives 46 affected of 46 originally correct Pythia answers and 19 of 146 correct Qwen answers. Before inference we require at least 20 affected questions in development and 30 in the test panel to interpret a comparison. We resample the 400 questions with replacement 10,000 times, keeping each question's four runs together and allocating $.05/8$ to each tail over the four contrasts. This procedure resamples the observed returns and holds the fitted rankings, hardware and schedules fixed. It does not reconstruct the queue. We treat the unranked round-robin and single-edit comparisons as descriptive. Table~\ref{tab:arc-backup} gives the development counts, times and first-edit results.

\begin{table}[H]\centering\small
\setlength{\tabcolsep}{4pt}
\begin{adjustbox}{max width=\linewidth}
\begin{tabular}{@{}lrrrrrrrrr@{}}\toprule
 & \multicolumn{2}{c}{Development} && \multicolumn{2}{c}{Clock (s)} && \multicolumn{3}{c}{First-edit discoveries}\\
\cmidrule(lr){2-3}\cmidrule(lr){5-6}\cmidrule(l){8-10}
Checkpoint & Affected & Flip edits & Batch & Shared & Search & Round robin & Unranked & Fitted & Grad.\\\midrule
Pythia-1.4B & 44 & 1827 & 64 & 2.20 & 4.16 & 17 & 67 & 82 & 82\\
Qwen2.5-7B-Instruct & 22 & 181 & 16 & 5.35 & 24.42 & 32 & 15 & 13 & 13\\
\bottomrule\end{tabular}
\end{adjustbox}
\caption{ARC-Challenge enrollment, clocks and equal-opportunity selection. Rows are checkpoints, clocks are in seconds, and yields and discoveries are in questions. Development has 160 questions and 2,400 edits. Round robin gives the unranked baseline's mean clocked yield. The final three columns instead give one edit to each of the 400 test questions and use an independent single-prompt scan. Fitted uses five forward features, and both models ran on an NVIDIA L40S in BF16. The fitted rules' first edits find more failures than the unranked first edit on Pythia and fewer on Qwen.}\label{tab:arc-backup}
\end{table}

\paragraph{Batch shape.}
Changing batch shape in BF16 affects 116 original Pythia answers and at least one observed edited answer on 69 questions. Excluding the union of 163 questions leaves 6, 10 and 6 confirmations for Direct, Fitted and Gradient. For Qwen the corresponding counts are 5 original answers and 46 questions with differing edited answers. Excluding the union of 49 questions leaves 17, 12 and 4 confirmations.

\paragraph{Numerical repeat on the same questions.}
The original-answer discrepancies compare individual BF16 prompts with batches of eight. After observing 116 discrepancies for Pythia we specified an FP32 repeat for any checkpoint with more than four discordant original predictions. Qwen had five, so both qualified. We scored the original prompts singly, retained individual confirmation and disabled TF32. We refitted both development rankers, retimed the forward batch sizes and reran all four workflows. We also compared every edited winner under individual and deployment batch shapes. This post-hoc repeat changes the numerical implementation while keeping the question panel fixed (Table~\ref{tab:arc-precision}).

\begin{table}[H]\centering\small
\setlength{\tabcolsep}{4pt}
\begin{adjustbox}{max width=\linewidth}
\begin{tabular}{@{}lrrrrrr@{}}\toprule
& \multicolumn{2}{c}{Clock (s)} & \multicolumn{3}{c}{First-edit discoveries} & Differing edited winners\\
\cmidrule(lr){2-3}\cmidrule(lr){4-6}
Checkpoint & Shared & Search & Unranked & Fitted & Grad. & Single vs.\ batched\\\midrule
Pythia-1.4B & 12.87 & 20.37 & 63 & 92 & 92 & 0/6,000\\
Qwen2.5-7B-Instruct & 30.97 & 148.02 & 13 & 19 & 20 & 0/6,000\\
\bottomrule\end{tabular}
\end{adjustbox}
\caption{FP32 timing and equal-opportunity checks on the same 400 ARC questions. Rows are checkpoints, clocks are in seconds and discoveries in questions. Each original is scored singly. First-edit counts give each question one trial without a clock. The last column checks all 15 edits per question. Fitted uses five forward features. Table~\ref{tab:fresh-comqa} gives the time-limited yields. No edited winner differs between single and batched scoring.}\label{tab:arc-precision}
\end{table}

\paragraph{Following the letter or the text.}
We also examine the BF16 models on questions answered correctly when scored singly. When the correct text moves, a model can keep its original letter, follow the text to its new letter or choose a third answer. Of 1,062 Pythia edits moving the correct choice, 708 preserve the letter and 107 preserve the answer text. For Qwen the corresponding counts are 66 and 3,814 out of 3,962. These denominators count edits, with several edits per question.

\section{Matched search controls and larger checkpoints}\label{app:new-audits}
This appendix adds the unranked control to the ComQA clocks, extends the audits to further wordings and checkpoints, and records the first-sweep and query-order studies.
\subsection{Matched forward search on the same ComQA targets}\label{app:rr-comqa}
With round robin on the same clock, no interval for Fitted minus RR excludes zero on any ComQA row (Tables~\ref{tab:rr-forward}--\ref{tab:comqa-grad-contrasts}).

Direct visits each query once and scores its 15 edits together. RR uses a hash of the query ID and edit mask to order edits without their scores. Fitted uses the same four-feature logistic rule. Gradient adds its fifth feature once per query, on the clock. It caches the ranking for later visits. All four workflows charge original scoring and stop at the same deadline. Each method appears once in each run position. The raw-margin comparison in Table~\ref{tab:rr-forward} is a separate four-arm clock.

We average each query's confirmation indicator across rotations. In 20,000 paired bootstrap replicates \citep{efron1979bootstrap} we resample query IDs, retaining the observed clocks and schedules. The earlier forward-only comparison adjusts four contrasts per checkpoint in Table~\ref{tab:comqa-forward-contrasts}. The rerun adjusts all six in Table~\ref{tab:comqa-grad-contrasts}. Percentile tails use $.025/m$ for $m$ contrasts. The intervals condition on the observed questions, fits, distractors and machines.

\begin{table}[H]\centering\small
\setlength{\tabcolsep}{5pt}
\begin{tabular}{@{}lrrrrrrrl@{}}\toprule
 & \multicolumn{2}{c}{Exhaustive} & & \multicolumn{4}{c}{Confirmed by deadline} & Fitted $-$ RR\\
 \cmidrule(lr){2-3}\cmidrule(lr){5-8}
 Model & Correct & Affected & Clock (s) & Direct & RR & Raw margin & Fitted & Adjusted 95\% CI\\\midrule
 \multicolumn{9}{@{}l}{\emph{Original panel, 200 query clusters}}\\
Mamba-1 130M & 128 & 41 & 10.31 & 27.75 & 32 & 32 & 34 & $[-5,9]$\\
Mamba-1 370M & 170 & 41 & 26.31 & 30.25 & 36 & 36 & 34 & $[-6,0]$\\
Mamba-2 1.3B & 190 & 24 & 79.8 & 20 & 21 & 21 & 22.5 & $[-2.5,6]$\\
Pythia 1.4B & 179 & 26 & 61.73 & 20 & 26 & 26 & 26 & $[0,0]$\\
\midrule\multicolumn{9}{@{}l}{\emph{Fresh panel, 240 query clusters}}\\
Mamba-1 130M & 144 & 54 & 20.79 & 36 & 49.5 & 49 & 50 & $[-4.5,5.5]$\\
Qwen2.5-7B & 239 & 7 & 94.76 & 4 & 4 & 4 & 3 & $[-4,0]$\\
\bottomrule\end{tabular}
\caption{Earlier control with four forward-only workflows. Rows are checkpoints by panel. Correct and Affected count queries in the exhaustive check, Clock is the deadline in seconds, confirmed counts are queries averaged over rotations, and the last column is the paired interval in queries. Raw margin orders the query queue by the original margin and follows RR's fixed edit order. The other workflows share the fitted queue. This control is separate from the Gradient clock. Shown intervals retain the original three-contrast adjustment. Table~\ref{tab:comqa-forward-contrasts} gives the enlarged interval family. Every Fitted minus RR interval includes zero.}\label{tab:rr-forward}
\end{table}

\begin{table}[H]\centering\small
\begin{tabular}{@{}lllll@{}}\toprule
Checkpoint & R $-$ D & F $-$ R & F $-$ D & F $-$ M\\\midrule
Mamba-1 130M & $[-5.5,14.25]$ & $[-5,9]$ & $[-3.5,16.25]$ & $[-5,9]$\\
Mamba-1 370M & $[-2.25,14.25]$ & $[-6,0]$ & $[-3.75,11.75]$ & $[-6,0]$\\
Mamba-2 1.3B & $[-5.01,8]$ & $[-3,6.5]$ & $[-3,8.5]$ & $[-3,6.5]$\\
Pythia 1.4B & $[1,13]$ & $[0,0]$ & $[1,13]$ & $[0,0]$\\
\midrule\multicolumn{5}{@{}l}{\emph{Fresh panel}}\\
Mamba-1 130M & $[3.5,24.5]$ & $[-5,5.5]$ & $[4,25]$ & $[-4,7]$\\
Qwen2.5-7B & $[-5,5]$ & $[-4,0]$ & $[-6,3]$ & $[-4,0]$\\
\bottomrule\end{tabular}
\caption{Intervals from the clock with four forward-only workflows, in confirmed queries. Rows are checkpoints and each column is the first workflow minus the second. Paired 95\% family adjustment is within a row. D = Direct, R = round robin, F = Fitted and M = Raw margin. Fitted is not separated from R or M on any row.}\label{tab:comqa-forward-contrasts}
\end{table}

\begin{table}[H]\centering\small
\begin{tabular}{@{}lllllll@{}}\toprule
Checkpoint & R $-$ D & F $-$ R & F $-$ D & R $-$ G & F $-$ G & D $-$ G\\\midrule
Mamba-1 130M & $[-6,15]$ & $[-5,10]$ & $[-4,17]$ & $[-3,16]$ & $[2,16]$ & $[-6.5,10.5]$\\
Mamba-1 370M & $[-2.25,16]$ & $[-8,0]$ & $[-4.25,12]$ & $[0,12]$ & $[0,7]$ & $[-10.5,7.25]$\\
Mamba-2 1.3B & $[-6,8]$ & $[-4,6]$ & $[-4,9]$ & $[0,16]$ & $[2,16]$ & $[-2,15]$\\
Pythia 1.4B & $[0.75,12.75]$ & $[0,0]$ & $[0.75,12.75]$ & $[1,13]$ & $[1,13]$ & $[-5,5.5]$\\
\midrule\multicolumn{7}{@{}l}{\emph{Fresh panel}}\\
Mamba-1 130M & $[3,26]$ & $[-5,5]$ & $[4,26]$ & $[0,19]$ & $[2,17]$ & $[-16,6]$\\
Qwen2.5-7B & $[-5,5]$ & $[-4,0]$ & $[-6,3]$ & $[0,7]$ & $[0,4]$ & $[-3,8]$\\
\bottomrule\end{tabular}
\caption{Gradient clock intervals in confirmed queries. Rows are checkpoints and each column is the first workflow minus the second. Paired 95\% family adjustment is within a row. D = Direct, R = round robin, F = Fitted and G = Gradient. Every F $-$ R interval includes zero.}\label{tab:comqa-grad-contrasts}
\end{table}

\paragraph{Fresh ComQA costs.} At 130M the rerun charges 4.92 s for original scoring, features and the queue, then 15.79 s for search. Mean time actually used includes any final call crossing the deadline. That mean is 15.87, 15.80, 15.80, 15.80 s for Direct, RR, Fitted and Gradient, respectively. Calls after the deadline yield no confirmations. Every edited decision in this rerun agrees with the independently banked scan.

\paragraph{Differences across execution shapes.}
Across the matched runs the Qwen2.5-7B Gradient ledger contains 5 affected queries with at least one differing prediction across execution shapes, while the fresh 130M ledger has none. We show actual clocked returns and count affected queries from the independent reference scan. With these small Qwen counts, the reported intervals describe this panel's observed numerical implementation. On the 240-target Qwen cohort, 60 returned choices disagree with the exhaustive batch, including at least one on each of 5 affected targets. The third-wording runs give 40 such disagreements for Qwen and 28 for Mistral, on 1 and 2 affected targets. The clock tables count outcomes actually returned. The low event counts and these numerical differences preclude a reliable ranking of methods on the 7B ComQA conditions.

\subsection{Human query wordings absent from the records}\label{app:nonverbatim}
Changed answers remain rare at 7B when the query wording is absent from the records (Table~\ref{tab:hard-comqa}).

We select a third wording from ComQA by minimizing its maximum string similarity to the two record wordings, before scoring. Eligibility and foil assignment are fixed without model outcomes. The post-hoc panel tests whether verbatim matching accounted for the low event count at 7B. The Qwen and Mistral models use native chat templates and BF16 scoring. The clock and candidate set are fixed within each model. Intervals use the three paired fitted-versus-forward contrasts within each row, with 10,000 resamples at the query-cluster level. Low event counts limit these comparisons.

\begin{table}[H]\centering\small
\setlength{\tabcolsep}{4pt}
\begin{tabular}{@{}lrrrrrrrll@{}}\toprule
Model & $n$ & Correct & Affected & Clock (s) & Direct & RR & Raw & Fitted & Fitted $-$ RR CI\\\midrule
Qwen2.5-7B & 190 & 186 & 3 & 75 & 2 & 2 & 2 & 3 & $[0,4]$\\
Mistral-7B & 190 & 168 & 9 & 79.39 & 9 & 9 & 9 & 7 & $[-6,0]$\\
\bottomrule\end{tabular}
\caption{Third-wording ComQA. Rows are models. $n$, Correct and Affected count queries, Clock is in seconds, the four workflow columns count confirmed failures averaged over four timing rotations, and the last column is the paired interval in queries. RR uses the fixed unranked edit order and the same query queue as Fitted and Direct. Raw denotes the raw-margin query queue with the same unranked edits. Affected queries are too few to rank the workflows.}\label{tab:hard-comqa}
\end{table}

\paragraph{Enrollment check.}
In a separate enrollment check we retrieve lexical foils from a disjoint pool and take up to 1,200 test targets with three wordings. On Qwen2.5-7B-Instruct, 649 of 662 originals are correct and 7 show a change confirmed by a single-prompt repeat. Originals scored singly and batched disagree on 1 target. We use this panel to count eligible failures before a timing study.

\subsection{Mistral-7B on the ARC choice permutations}\label{app:arc-strong}
On Mistral-7B the fitted order improves on the first unranked edit, but its interval against RR under the deadline includes zero.

Mistral uses the same prompts and roles as the other ARC models. Of 116 correct development originals, 48 are affected. The ranker sees 579 changed edits among all 2,400 development edits. The selected forward batch size is 32. The shared original scoring and search allowances are 5.45 and 22.81 seconds. Every timed confirmation uses a singleton forward. All clock comparisons use BF16 and the original batched winners.

On all 6,000 edits, comparison of a scan at the selected batch size with the archived singleton oracle gives 51 different predictions, including differences on 25 of 110 affected queries. The repeated singleton scan agrees with the oracle on every edit. Three of 400 original answers differ by batch shape. To see where answers go, we count only edits on which keeping the letter and keeping the text are distinguishable. Among 3363 edits that move the correct answer on a singleton-correct original, 2940 follow the answer text, 152 keep the same letter and 271 pick a third answer. In the batched run the oracle remains the original singleton evaluation.

With one edit per question, Fitted finds 50 failures, Gradient 51 and RR 35. The paired first-edit intervals are $[2,29]$ for Fitted minus RR, $[2,30]$ for Gradient minus RR and $[-4,0]$ for Fitted minus Gradient. They adjust across the three first-edit contrasts. The timing comparison adjusts the six contrasts separately for each checkpoint and precision (Table~\ref{tab:arc-all-contrasts}). We resample questions 20,000 times and keep all four rotations per query.

\begin{table}[H]\centering\small
\begin{tabular}{@{}lllllll@{}}\toprule
Checkpoint & R $-$ D & F $-$ R & F $-$ D & R $-$ G & F $-$ G & D $-$ G\\\midrule
Pythia-1.4B (BF16) & $[-5,14]$ & $[-6,11]$ & $[1,14]$ & $[-4,15]$ & $[1,15]$ & $[0,4]$\\
Qwen2.5-7B (BF16) & $[-13,5.5]$ & $[-10,8]$ & $[-14,5]$ & $[9,35]$ & $[9,32]$ & $[12,38.5]$\\
Pythia-1.4B (FP32) & $[27,59]$ & $[0,0]$ & $[27,59]$ & $[23.75,54]$ & $[23.75,54]$ & $[-9.75,-0.25]$\\
Qwen2.5-7B (FP32) & $[-12,0]$ & $[-8.75,7.17]$ & $[-13.5,1]$ & $[1,20]$ & $[2.5,18]$ & $[6,26]$\\
Mistral-7B (BF16) & $[-3.5,32.5]$ & $[-14.25,17]$ & $[-4.25,36.25]$ & $[13.25,49.25]$ & $[19,47]$ & $[1.25,32.92]$\\
\bottomrule\end{tabular}
\caption{All clock contrasts in confirmed failures on the common ARC panel. Rows are checkpoint and precision, and each column is the first workflow minus the second. Intervals use a six-contrast 95\% family adjustment within each row. D = Direct, R = round robin, F = Fitted and G = Gradient. The Qwen FP32 repeat misses the planned development-event floor and remains descriptive. In Pythia FP32 both F and R confirm all 92 affected questions, so that row cannot separate them. Every F $-$ R interval includes zero.}\label{tab:arc-all-contrasts}
\end{table}

\subsection{First-sweep costs on common workloads}\label{app:sweep}
This subsection records how the first-sweep timings in Table~\ref{tab:break-even-clocks} were collected. They describe one full sweep, not an audit under a deadline.

We reused locked question order, candidate banks and original predictions for the two original ComQA panels and both BF16 ARC checkpoints. All four timing runs use one NVIDIA L40S per checkpoint. We warm the model, then alternate arm order over four complete sweeps. Each round-robin sweep scores the first unranked edit on every query. Each Direct sweep scores all 15 edits on every query. We keep this workload intact even if an early candidate flips. The clock runs from prepared prompts through synchronized answer IDs. ComQA uses one query's four options at a time for round robin and the preselected batch size for Direct. ARC batches across queries for both methods using the deployment batch size (16 for Qwen and 32 for Mistral). For ARC we time the same singleton confirmation rule separately. Within either sweep, only one confirmed change per query counts. Original scoring is off the first-sweep clock and charged to all arms in the deadline audits.

\begin{table}[H]\centering\small
\setlength{\tabcolsep}{4pt}
\begin{adjustbox}{max width=\linewidth}
\begin{tabular}{@{}lrrrrr@{}}\toprule
 & First / & \multicolumn{2}{c}{Forward} & \multicolumn{2}{c}{Confirmation}\\
 \cmidrule(lr){3-4}\cmidrule(l){5-6}
Model & affected & RR & Direct & RR & Direct\\\midrule
\multicolumn{6}{@{}l}{\emph{ComQA, 200 queries}}\\
Mamba-1 130M & 16/41 & 12.05 & 67.09 & --- & ---\\
Mamba-1 370M & 19/41 & 27.37 & 209.84 & --- & ---\\
\multicolumn{6}{@{}l}{\emph{ARC, 400 queries}}\\
Qwen2.5-7B & 15/49 & 11.96 & 144.73 & 3.98 & 11.88\\
Mistral-7B & 35/110 & 12.48 & 136.62 & 13.41 & 32.47\\
\bottomrule\end{tabular}
\end{adjustbox}
\caption{First-sweep costs in ms per query on a common workload, averaged over four rotations. Rows are models, grouped by panel. First/affected uses a frozen exhaustive reference and the first fixed unranked edit. ARC confirmation pays for singleton checks after the batched returns, whereas ComQA scores candidate prompts directly. On every row the hit fraction exceeds the RR-to-Direct cost ratio.}\label{tab:break-even-clocks}
\end{table}

On ComQA neither arm changes any candidate answer relative to the reference bank. The 95\% intervals for the difference between first-hit fraction and timing ratio are $[0.062,0.365]$ and $[0.181,0.490]$, obtained by resampling question clusters with all four rotations paired. For ARC the RR/Direct mean confirmed counts are 11/41 on Qwen and 34/108 on Mistral. These counts require 33/100 and 86/209 singleton checks. The respective forward-only RR-to-Direct cost ratios are 0.083 and 0.091. The single-edit hit fraction in Figure~\ref{fig:break-even-edit} measures opportunity against the fixed exhaustive reference. Shape sensitivity can reduce that opportunity when a batched forward fails to flag a change for confirmation.

\paragraph{Visits under the deadline.}
Figure~\ref{fig:paired-audit} reports the audit under a deadline, with retirement and revisits. In that audit RR and Direct visit 400 and 167.5 Qwen questions on average, respectively. The Mistral counts are 400 and 136.5. Among the first 100 queued questions, 33 on Qwen and 40 on Mistral are affected. On the original 130M/370M ComQA panels, RR finds 16/17 additional confirmations after the first round. Each panel offers only a finite number of new failures to find.

\paragraph{Artifacts.} The supplement includes the inference scripts, compact tables, checksums and independently reconstructed counts.

\subsection{Query-order intervention and an additional Transformer}
\label{app:arc-queue}
This subsection shows that the query order changes the Direct--RR comparison on Qwen, and it adds OLMo-2 as a further Transformer (Table~\ref{tab:fresh-arc-deadline}).

We keep the 400 ARC-Challenge requests, the 15 option permutations, and the original development and timing roles. Direct and RR score the same queue until a common deadline set from the held-out timing batch. A valid failure requires a correct original and an edited answer that changes under singleton evaluation, confirmed before the deadline. Counts of affected queries come from singleton evaluation of all 15 edits of each test query.

The Qwen study interleaves Direct and RR on the fitted risk order and on 8 fixed random orders (batch 16, 24.73 s). Each rotation pairs both methods on the same permutation. Of 47 affected questions in all, the first 100 queued include 31 under risk order and 12.12 on average over random orders. The order interaction, random minus risk in the RR $-$ Direct yield, is $+12.75$ ($[+4.88,+21.04]$). Singleton and batched scoring disagree on 5 originals.

OLMo-2 uses the same question and edit IDs, its chat template and BF16 scoring on an L40S. We fit separate rankers for it on the same 160 development requests, which have 40 affected correct originals, then rotate Direct, RR and Gradient 6 times with the fitted risk order (batch 32, 22.50 s). The RR $-$ Gradient difference is $+33.67$ $[+19.67,+48.67]$, and Direct $-$ Gradient is $+17.33$ $[+4,+31.33]$. Singleton and batched originals differ on 2 questions.

\begin{table}[H]\centering\small
\begin{tabular}{@{}llrrrr@{}}\toprule
Checkpoint & Queue & Direct & RR & Gradient & RR $-$ Direct\\\midrule
Qwen2.5-7B-Instruct & Risk order & 33.75 & 31 & -- & $-2.75$ $[-11,+5.08]$\\
Qwen2.5-7B-Instruct & Random order & 19.62 & 29.62 & -- & $+10$ $[+1.62,+18.5]$\\
OLMo-2-1124-7B & Risk order & 53.33 & 69.67 & 36 & $+16.33$ $[+0.83,+32.33]$\\
\bottomrule
\end{tabular}
\caption{Mean singleton-confirmed failures within the synchronized search clock, conditioning on the 400-question panel and the live rotations. Rows are checkpoint and query order (Queue). Workflow columns count questions, and the last column is the paired difference with its interval. The 95\% intervals pair 20,000 query resamples and adjust three contrasts within each checkpoint. OLMo-2 uses six rotations and has no Fitted arm. On Qwen the RR $-$ Direct interval includes zero under the risk order and excludes it under random order. Random minus risk in RR $-$ Direct is $+12.75$ $[+4.88,+21.04]$.}
\label{tab:fresh-arc-deadline}
\end{table}

\end{document}